\documentclass{article} 
\usepackage{iclr2027_conference,times}

\usepackage{amsmath,amsfonts,bm}

\def\eqref#1{equation~\ref{#1}}

\def\1{\bm{1}}

\DeclareMathAlphabet{\mathsfit}{\encodingdefault}{\sfdefault}{m}{sl}
\SetMathAlphabet{\mathsfit}{bold}{\encodingdefault}{\sfdefault}{bx}{n}

\usepackage{hyperref}
\usepackage{url}
\usepackage{amssymb}
\usepackage{wrapfig}
\usepackage{graphicx}
\usepackage[export]{adjustbox}
\usepackage[table]{xcolor}
\usepackage{booktabs}

\usepackage[most]{tcolorbox}
\usepackage{algorithm}
\usepackage{algpseudocode}
\definecolor{revisionblue}{RGB}{0,70,180}

\title{Group-Relative Self-Verified Policy Optimization for Label-Free GUI Grounding}

\author{Junlong Li\textsuperscript{*, 1}, Chao Hao\textsuperscript{*, 1}, Zhengru Fang\textsuperscript{*, 2}, Lap-Pui Chau\textsuperscript{1}, Yi Wang\textsuperscript{†, 1}\\
\textsuperscript{1}The Hong Kong Polytechnic University\\
\textsuperscript{2}The Hong Kong University of Science and Technology\\
\small {\textsuperscript{*}Equal contribution, \textsuperscript{†}Corresponding author}\\
\texttt{\{junlong.li\}@connect.polyu.hk} \\
}

\iclrfinalcopy 
\begin{document}

\maketitle
\vspace{-17pt}
\begin{abstract}
Reinforcement learning for GUI grounding commonly relies on binary rewards that indicate whether a predicted click falls inside an annotated target region. Such rewards become uninformative when all rollouts in a group share the same outcome, and they also collapse near misses and distant errors into the same supervision. Our analysis further reveals that many near misses are produced with high confidence, suggesting that models often identify the approximate target region but lack sufficient clicking precision. These observations suggest that the missing supervision is not necessarily additional labels, but a graded signal that can exploit the model's own approximate localization.
Motivated by this, we propose Group-Relative Self-Verified Policy Optimization (GSVPO), which converts local re-observation and cross-trajectory self-verification into a continuous, label-free grounding reward. GSVPO samples multiple global click proposals, re-examines each proposal under an entropy-adaptive magnified view, and maps the refined predictions back to the original coordinate space. Candidates are then evaluated according to their agreement with the ensemble of refined predictions across trajectories, preserving graded spatial distinctions without requiring ground-truth coordinates. The resulting signal provides a unified interface for training-free candidate reweighting, label-free test-time reinforcement learning, and reward augmentation for standard GRPO. Across six GUI grounding benchmarks and six vision-language models, training-free GSVPO improves 32 of 36 model--benchmark pairs, with an average gain of 6.03 percentage points.
\end{abstract}
\vspace{-9pt}

\section{Introduction}
\label{sec:introduction}

While CLI and code agents have advanced rapidly, graphical user interfaces remain indispensable for general-purpose computer use \citep{hu2026toolcua}, making accurate visual grounding a core capability. A single misplaced click can invalidate an otherwise correct action plan, yet reliable grounding remains difficult in high-resolution interfaces containing tiny targets, and dense controls.

Reinforcement learning, particularly Group Relative Policy Optimization (GRPO)~\citep{shao2024deepseekmathpushinglimitsmathematical,guo2025deepseek}, has recently become a common paradigm for training GUI grounding models~\citep{luo2025gui,lu2026ui,Sager_2026,yuan2025enhancingvisualgroundinggui}. Most existing methods rely primarily on sparse ground-truth rewards, typically a binary click reward indicating whether a predicted coordinate falls inside the annotated target region. Format or validity rewards may be added, but the core grounding signal remains the group-relative success–failure contrast. This creates an inherent degeneracy: when all rollouts hit the target or miss it, the binary grounding rewards become identical, and the grounding objective contributes no effective policy gradient.

Existing methods \citep{zhou2026gui,luo2025gui,liu2025infigui,li2026guic2coarsetofineguigrounding,liu2025infiguig1advancingguigrounding} typically address this issue through \emph{pre-training data filtering}. For example, only \emph{mixed} groups, i.e., those with a success rate strictly between 0 and 1, are retained after sampling several clicks per example. However, GRPO is inherently on-policy: rollouts are repeatedly sampled from the current policy, whose distribution evolves throughout optimization. Consequently, an example that is mixed under the initial policy may soon become all-correct as the model improves, while stochastic decoding and policy shifts may also turn difficult examples into all-wrong groups. A one-time filter therefore cannot ensure informative gradients throughout training.

\begin{figure*}
    \centering
    \vspace{-18pt}
    \includegraphics[width=1\linewidth]{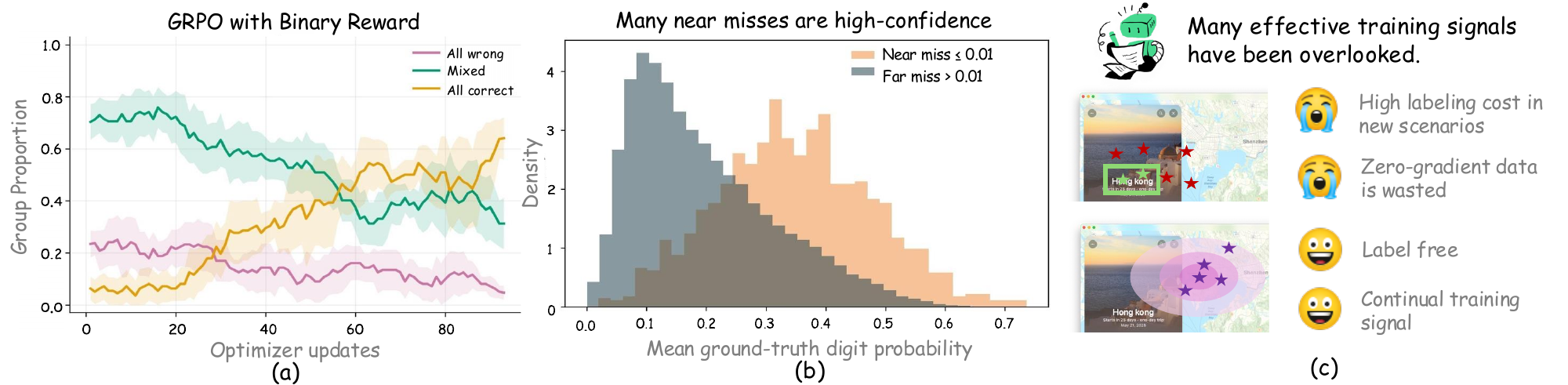}
\vspace{-14pt}
    \caption{(a) shows the dynamic changes of pre-filtered training samples during training. (b) shows that incorrect clicks closer to the ground truth tend to have higher average confidence. A ``near miss" is an incorrect click within 0.01 normalized screenshot coordinates of the nearest target-box boundary. (c) shows the advantages of the GSVPO reward design.}
    \vspace{-15pt}
    \label{fig1}
\end{figure*}

We empirically examine this limitation by simulating the pre-filtering procedure. From around 18000 candidate samples from UI-BERT \citep{bai2021uibertlearninggenericmultimodal}, SeeClick \citep{cheng2024seeclickharnessingguigrounding}, and OS-Atlas \citep{wu2024osatlasfoundationactionmodel}, we use Qwen2.5-VL-3B \citep{bai2025qwen25vltechnicalreport} to sample eight clicks per sample at temperature 1.0 and select 1,500 samples whose outcomes are initially mixed. We then train the model with binary-reward GRPO under the same sampling configuration and record the online group composition. As shown in Fig.\ref{fig1}(a), the mixed-group ratio drops from 71\% to 32\%. Consequently, an increasing fraction of rollouts receives identical rewards and contributes no grounding gradient. This confirms that mixedness is a transient property of the current policy rather than an intrinsic property of an example, and that static filtering only postpones binary-reward saturation.

This naturally raises another question: when binary reward contrast vanishes, are such rollouts truly uninformative, or do they retain exploitable spatial structure? By analyzing the recorded 8-click test rollouts of candidate samples, we uncover a second, complementary finding. Incorrect clicks are not distributed uniformly: many lie close to the target boundary and are generated with substantially higher token-level confidence than distant errors (Fig.~\ref{fig1}(b)). These predictions often identify the correct region but miss the target because of limited spatial precision, sometimes through only a small coordinate error. Binary reward treats such near misses exactly like unrelated clicks, discarding evidence that the model already knows approximately where the target is. This also highlights a limitation of relying solely on ground-truth label supervision: near target boundaries, small coordinate deviations can lead to sharply different rewards for visually similar clicks. These considerations motivate a complementary label-free training signal that provides continuous, within-group distinctions among candidate actions without requiring costly ground-truth bounding boxes. Therefore, since near misses may provide valuable evidence of approximate target localization, we ask whether revisiting each proposed region at higher visual resolution and self-verifying the resulting clicks can yield this training signal that without ground-truth supervision.

Humans rarely commit to a difficult click based solely on a single global observation; instead, they focus on a candidate region, inspect it at a finer scale, and verify the local evidence before acting. Motivated by these, we translate this verify-before-act behavior into a self-supervised group-wise mechanism. Specifically, we propose \textbf{GSVPO}, a \textbf{G}roup-Relative \textbf{S}elf-\textbf{V}erified \textbf{P}olicy \textbf{O}ptimization framework that constructs continuous grounding rewards without target-coordinate supervision. GSVPO first samples multiple proposals from the full screenshot. Each proposal defines a magnified local view, on which the same model grounds the instruction again; the refined coordinates are then mapped back to the original image. Crucially, GSVPO does not judge a proposal by whether it agrees only with its own refinement: an incorrect proposal may remain self-consistent after zooming and thereby reinforce its original error. Instead, every proposal is evaluated against the ensemble of locally verified coordinates from all trajectories. A candidate receives a high reward when it is supported by multiple independently initialized local observations, while isolated or trajectory-specific predictions receive lower rewards. This cross-trajectory agreement converts the model’s sampling diversity into a source of supervision and yields a graded reward that preserves useful distinctions between near misses, plausible candidates, and clear outliers, even when binary hit-testing assigns them the same value. To make local verification reliable across targets of different sizes and uncertainty levels, GSVPO further uses the entropy of the coordinate-generation tokens to adapt the verification window: higher-uncertainty clicks are magnified more for a fine-grained view, while lower-uncertainty ones are magnified less to preserve visual context.

GSVPO's cross-trajectory self-verified advantages support three complementary uses: training-free logit reweighting with frozen parameters \citep{li2026justintimereinforcementlearningcontinual}, label-free test-time reinforcement learning \citep{zuo2025ttrltesttimereinforcementlearning}, and reward augmentation for standard GRPO. Across six GUI grounding benchmarks and six vision-language models, GSVPO consistently improves grounding performance. One epoch of label-free adaptation on ScreenSpot-V2 \citep{wu2024osatlasfoundationactionmodel} also transfers to unseen benchmarks, while controlled training shows that the GSVPO reward alone outperforms binary supervision and that combining both rewards performs best.

Our contributions are threefold:
\begin{itemize}
    \item We show that pre-filtered mixed examples do not remain informative during on-policy GRPO and identify confident near misses as revealing that the model may know the approximate target location but lack precise clicking capability, from which we attempt to create intrinsic, usable training signals.
    \item We introduce GSVPO, which converts entropy-guided cross-trajectory local verification into a continuous, label-free, group-relative grounding reward.
    \item We validate GSVPO as a training-free decoding method, a label-free test-time reinforcement learning objective, and an auxiliary reward for supervised GRPO across diverse models and benchmarks.

\end{itemize}

\section{Related Work}

Existing GUI grounding methods follow two complementary directions. Test-time enhancement methods \citep{lee2025reguidedataefficientgui,hao2025uncertaintyawareguiagentadaptive,nguyen2025improvedguigroundingiterative} keep the backbone frozen and use additional computation to improve visual recognition and click precision. Training-based methods instead adapt a base model to GUI tasks through supervised fine-tuning (SFT) \citep{qin2025uitarspioneeringautomatedgui,gou2025navigatingdigitalworldhumans} or reinforcement learning (RL) \citep{chen2026guieyestoolaugmentedperceptionvisual,zhao2026learningguigroundingspatial}. Recent work has increasingly adopted reinforcement learning objectives, particularly GRPO.

\paragraph{Test-time enhancement.}
The prevailing strategy is to reduce visual redundancy by magnifying or cropping the region likely to contain the target \citep{pei2026adazoomguiadaptivezoombasedgui}. DiMo-GUI \citep{wu2025dimoguiadvancingtesttimescaling} progressively narrows attention through dynamic iterative zooming, whereas UI-Zoomer \citep{tang2026uizoomeruncertaintydrivenadaptivezoomin} treats both zoom triggering and crop scale as an uncertainty-estimation problem. GUI-RC \citep{du2025testtimereinforcementlearninggui} aggregates multiple localization attempts through a spatial voting mechanism, and BAMI \citep{zhang2026bamitrainingfreebiasmitigation} uses coarse-to-fine focusing and external candidate selection to improve click precision. These methods, however, either infer consistency primarily from full-screenshot predictions, which can preserve errors caused by tiny targets or visually similar distractors, or rely on a single zoom trajectory, making them vulnerable to trajectory-specific error amplification.

\paragraph{RL-based GUI grounding.}
Most GRPO-based methods like GUI-R1 \citep{luo2025gui}, GUI-G1 \citep{zhou2026gui}, InfiGUI-R1 \citep{liu2025infigui}, and GUI-C$^2$ \citep{li2026guic2coarsetofineguigrounding}  use a binary reward; even with pre-filtering, gradient degradation (Fig.\ref{fig1}(a)) still limits the performance ceiling as training scales. In contrast, GUI-RCPO \citep{du2025testtimereinforcementlearninggui} and R-OPSD \citep{xuan2026testtimeselfevolvingguivisual} move toward test-time reinforcement learning, obtaining continuous training signals without ground-truth coordinates. However, GUI-RCPO derives its reward from full-screenshot voting and therefore remains susceptible to shared distractor errors, whereas R-OPSD requires an additional reflector model in the optimization loop. Moreover, both methods leave the resolution bottleneck of extremely small targets on complex interfaces largely unaddressed \citep{liu2026drsguidynamicregionsearch}.

GSVPO addresses the aforementioned limitations while remaining applicable to both test-time enhancement and test-time reinforcement learning. 

\section{Method}
\label{sec:method}

\begin{figure*}
    \centering
    \vspace{-15pt}
    \includegraphics[width=1\linewidth]{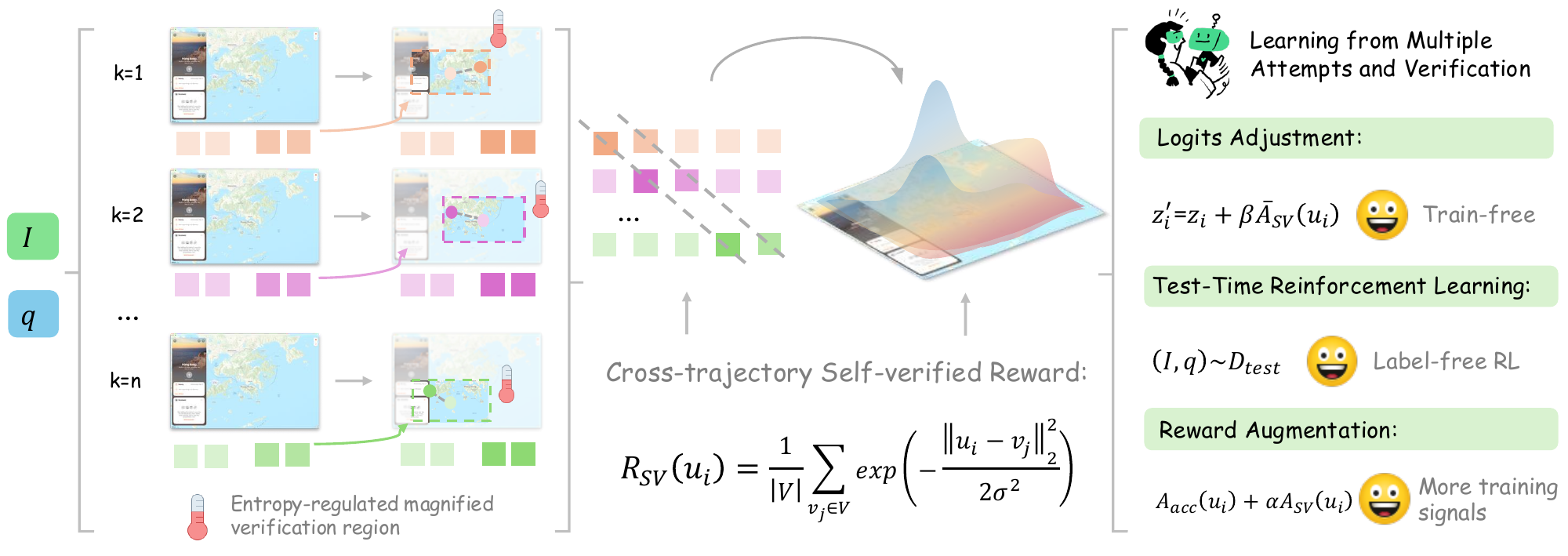}
\vspace{-12pt}  
    \caption{Overview of GSVPO. The model re-examines each proposed region in an entropy-guided magnified view. Cross-trajectory agreement provides a label-free reward for training-free reweighting, test-time reinforcement learning, and reward augmentation.}
    \vspace{-10pt}
    \label{fig2}
\end{figure*}

We consider a screenshot-instruction pair $x=(I,q)$ and a grounding policy
$\pi_\theta(a\mid x)$ that emits a normalized click coordinate
$a=(a_x,a_y)\in[0,1]^2$. GSVPO replaces the external binary decision boundary with an \emph{intrinsic verification process} derived from the policy's own spatial predictions. The central idea is to reinterpret additional model computation as a source of supervision rather than merely as an inference-time refinement mechanism. Concretely, it consists of three stages as shown in Fig.\ref{fig2}:
(i) \emph{grouped proposal generation}, which exposes multiple spatial modes of
the current policy;
(ii) \emph{uncertainty-conditioned local verification}, which allocates visual resolution according to coordinate uncertainty; and (iii) \emph{cross-trajectory consensus estimation}, which converts agreement among the resulting trajectories into a continuous group-relative preference.

\subsection{Grouped Spatial Hypothesis Generation}
\label{sec:gsvpo_proposals}

For each input $x$, we first construct a set of grounding hypotheses from the
same policy that is subsequently optimized. We retain one deterministic mode of the policy through greedy decoding and sample the remaining hypotheses stochastically:
\begin{equation}
  a_0=\arg\max_a\pi_\theta(a\mid x),\qquad
  a_i\sim\pi_{\theta,T}(a\mid x),\quad i=1,\ldots,K,
  \label{eq:proposal_sampling}
\end{equation}
where $T$ is the decoding temperature. We denote the resulting set by
$\mathcal{A}=\{a_i\}_{i=0}^{K}$. Grouping is important for two reasons. It
matches the relative-comparison structure of GRPO, and it attempts to reduce the risk that a single persistent mistake is promoted solely because it is internally consistent, by encouraging stochastic proposals.

\subsection{Entropy-Conditioned Local Re-Observation}
\label{sec:gsvpo_verification}

\paragraph{Proposal-conditioned re-observation.}
For each proposal $a_i$, we crop the screenshot around that coordinate,
resize the crop to the model's visual-token budget, and ask the same policy to
ground the instruction again:
\begin{equation}
  I_i^{\mathrm{loc}}=\mathcal{C}(I;a_i,w_i,h_i),\qquad
  \widetilde v_i=\arg\max_v\pi_\theta(v\mid I_i^{\mathrm{loc}},q).
  \label{eq:local_grounding}
\end{equation}
The inverse crop transform $M_i^{-1}$ maps the prediction back to the
original coordinate system, $v_i=M_i^{-1}(\widetilde v_i)$. The verification
set is $\mathcal{V}=\{v_i\}_{i=0}^{K}$. Boundary-aware padding is applied whenever a crop intersects the screenshot boundary, ensuring that the inverse transformation remains well-defined.

\paragraph{Uncertainty as a visual-resolution controller.} A fixed crop is undesirable: a small window provides precision but can exclude the target, whereas a large window preserves context but weakens magnification.
We therefore infer the window from the uncertainty of the coordinate tokens.
Let $\mathcal{T}_x$ and $\mathcal{T}_y$ be the token positions used to decode
the two coordinates, and let $p_t(d)$ be the policy distribution at position
$t$. We accumulate axis-wise entropies
\begin{equation}
 H_x=-\sum_{t\in\mathcal{T}_x}\sum_d p_t(d)\log p_t(d),\quad
 H_y=-\sum_{t\in\mathcal{T}_y}\sum_d p_t(d)\log p_t(d),\quad H=H_x+H_y.
 \label{eq:entropy}
\end{equation}
The crop area decreases with uncertainty, within safe bounds:
\begin{equation}
 S(H)=\operatorname{clip}\!\left(S_0-\gamma(H-H_0),S_{\min},S_{\max}\right).
 \label{eq:crop_area}
\end{equation}
Thus an uncertain global click receives stronger magnification, while a
confident click retains more context. Total entropy alone, however, does not capture directional ambiguity. We therefore additionally exploit the anisotropy between horizontal and vertical uncertainty:
\begin{equation}
\begin{gathered}
 \rho_H=\left(\frac{H_x+\epsilon}{H_y+\epsilon}\right)^{\!\eta},\\
 w_i=\operatorname{clip}\!\left(\sqrt{S(H)\rho_H},w_{\min},w_{\max}\right),\quad
 h_i=\operatorname{clip}\!\left(\sqrt{S(H)/\rho_H},h_{\min},h_{\max}\right).
 \end{gathered}
 \label{eq:crop_shape}
\end{equation}
The window is elongated along the axis on which the model is less certain,
while its total extent remains controlled. Consequently, uncertainty determines not only \emph{how much} the model should
zoom, but also \emph{in which direction} additional visual evidence is most
valuable.
This couples the precision-context trade-off directly to an observable
property of the current policy rather than to a fixed dataset-level heuristic.

\subsection{Cross-Trajectory Self-Verification as Spatial Consensus}
\label{sec:gsvpo_reward}

The pair $(a_i,v_i)$ is a verification trajectory. Scoring $a_i$ only by its
paired $v_i$ is insufficient: a proposal that is stably wrong after cropping
would receive a high self-consistency score. GSVPO instead pools evidence
from all local observations. Let $\mathcal{U}=\mathcal{A}\cup\mathcal{V}$ and
define the Gaussian agreement kernel
$k_\sigma(u,v)=\exp(-\lVert u-v\rVert_2^2/(2\sigma^2))$. The reward of any
candidate $u\in\mathcal{U}$ is the empirical verification density
\begin{equation}
 R_{\mathrm{sv}}(u)=\frac{1}{|\mathcal{V}|}\sum_{v_j\in\mathcal{V}}
 k_\sigma(u,v_j),\qquad
 \sigma=\kappa\max_i\{w_i,h_i\}.
 \label{eq:sv_reward}
\end{equation}
The scale follows the verification resolution, making the score comparable
across targets of different sizes. A candidate supported by several
independently sampled local observations obtains a large density; an isolated
prediction, including a trajectory-specific self-consistent error, receives a
small density. This is a kernel-density view of consensus rather than a hard
majority vote, so near misses remain ordered by their distance to the shared
attractor.

We center and scale the reward within the complete group:
\begin{equation}
 A_{\mathrm{sv}}(u)=
 \frac{R_{\mathrm{sv}}(u)-\mu_{\mathcal U}}
 {\sigma_{\mathcal U}+\epsilon},\qquad
 \mu_{\mathcal U}=\frac{1}{|\mathcal U|}\sum_{u\in\mathcal U}R_{\mathrm{sv}}(u),
 \label{eq:sv_advantage}
\end{equation}
where $\sigma_{\mathcal U}$ is the corresponding standard deviation. The resulting $A_{\mathrm{sv}}$ transforms an absolute spatial-consensus score into a within-group preference in the same spirit as GRPO. Unlike a binary hit signal, this quantity can preserve relative distinctions among candidates even when all rollouts receive the same binary outcome.

\subsection{A Unified Interface for Policy Integration}
\label{sec:gsvpo_policy}

The construction above produces a single group-relative quantity,
$A_{\mathrm{sv}}$, that can be consumed either to select among candidates at
inference time or to optimize the policy parameters. It is computed for every
rollout group and is not gated on whether the binary reward is degenerate. For inference-time
reweighting, if $z_i=\log\pi_\theta(u_i\mid x)$ is the sequence score, we form
\begin{equation}
 z_i'=z_i+\beta A_{\mathrm{sv}}(u_i),\qquad
 q_{\mathrm{sv}}(u_i\mid x)=
 \frac{\pi_\theta(u_i\mid x)\exp(\beta A_{\mathrm{sv}}(u_i))}
 {\sum_j\pi_\theta(u_j\mid x)\exp(\beta A_{\mathrm{sv}}(u_j))}.
 \label{eq:logit_update}
\end{equation}
Selecting the candidate with the highest adjusted score applies the verified spatial preference without updating model parameters.

When parameter updates are permitted, the verified reward is used as the
rollout return. In the label-free setting, a weighted policy objective (with the reward
detached from back-propagation) is
\begin{equation}
 \mathcal{L}_{\mathrm{sv}}(\theta)=
 -\frac{1}{|\mathcal U|}\sum_{u_i\in\mathcal U}
 A_{\mathrm{sv}}(u_i)\log\pi_\theta(u_i\mid x).
 \label{eq:sv_objective}
\end{equation}
An optional reference constraint, used when preserving the starting model is
important, gives $\mathcal{L}=\mathcal{L}_{\mathrm{sv}}+\lambda
 D_{\mathrm{KL}}(\pi_\theta\Vert\pi_{\mathrm{ref}})$.

When target annotations are available, the same signal can be added as an
auxiliary reward. For
every rollout group, let
$A_{\mathrm{acc}}$ denote the usual advantage of the binary hit
reward and define
\begin{equation}
 A_{\mathrm{tot}}(u_i)=A_{\mathrm{acc}}(u_i)+\alpha A_{\mathrm{sv}}(u_i).
 \label{eq:combined_advantage}
\end{equation}
This advantage is inserted into the same GRPO clipped surrogate used by the
baseline, e.g.,
\begin{equation}
 \mathcal{L}_{\mathrm{GRPO}}=-\frac{1}{|\mathcal U|}\sum_i
 \min\!\left(r_iA_{\mathrm{tot}}(u_i),
 \operatorname{clip}(r_i,1-\varepsilon,1+\varepsilon)A_{\mathrm{tot}}(u_i)\right),
 \quad r_i=\frac{\pi_\theta(u_i\mid x)}{\pi_{\theta_{\rm old}}(u_i\mid x)}.
 \label{eq:grpo_combined}
\end{equation}
The experiments instantiate these interfaces as the three research questions in Section~\ref{sec:experiments}; the method itself is the shared self-verification signal rather than three separate algorithms.

\subsection{A Density-Estimation View of Cross-Trajectory Verification}
\label{sec:method_theory_summary}

The self-verification mechanism admits a simple interpretation as latent spatial
density estimation. If each
local verification is correct with probability $\rho$ and otherwise follows a
more dispersed distribution, then the population version of
Eq.~\eqref{eq:sv_reward} is a concentrated kernel around the latent target
plus a lower-amplitude outlier term. Under a uniform (or sufficiently smooth)
outlier component, its maximizer lies at (or in a neighborhood of) the target.
With $K+1$ conditionally independent verification trajectories, Hoeffding's
inequality~\citep{hoeffding1963probability} gives an exponentially decreasing probability of reversing the
ordering of two candidates whose population rewards differ by $\Delta$:
$\Pr[\widehat R(u_+)\leq\widehat R(u_-)]\leq
2\exp(-(K+1)\Delta^2/2)$. This guarantee is conditional rather than absolute, which also clarifies the limitation of label-free consensus:
if all global proposals and all local re-observations collapse onto the same
incorrect distractor, consensus can reinforce that shared error. GSVPO is
therefore designed to mitigate single-trajectory error propagation and retain
useful signal for near misses, not to recover every target without labels.
Full proofs are discussed in Appendix~\ref{app:gsvpo_theory}.


\section{Experiment}
\label{sec:experiments}

We organize our experiments around three research questions that correspond to three complementary uses of GSVPO:
\begin{itemize}
    \item \textbf{RQ1: Training-free inference.} Can GSVPO improve a frozen grounding policy by directly reweighting its decoding logits, without any parameter update?
    \item \textbf{RQ2: Test-time reinforcement learning.} Can the label-free reward support direct adaptation on an unlabeled test distribution, and does the resulting policy transfer beyond the adaptation benchmark?
    \item \textbf{RQ3: Reward design for policy optimization.} Can the self-verified reward train a grounding policy without ground-truth supervision, and can it serve as an auxiliary reward alongside the conventional binary reward when annotations are available?
\end{itemize}

\subsection{Experimental Setup}
\label{sec:experimental_setup}

\paragraph{Models, Benchmarks and Evaluation Metric.}
We evaluate performance on six benchmarks covering heterogeneous interfaces and difficulty levels: ScreenSpot-Pro \citep{li2025screenspotproguigroundingprofessional}, ScreenSpot-V2, ScreenSpot \citep{cheng2024seeclickharnessingguigrounding}, MMBench-GUI \citep{wang2025mmbenchguihierarchicalmultiplatformevaluation}, OSWorld-G, and OSWorld-G-R~\citep{xie2025scalingcomputerusegroundinguser}. For training-free evaluation, we use six GUI-capable vision-language models spanning different model families and scales: Qwen2.5-VL-3B, Qwen2.5-VL-7B \citep{bai2025qwen25vltechnicalreport}, Qwen3.5-4B \citep{qwenteam2026qwen35omnitechnicalreport}, UGround-V1-7B \citep{gou2025navigatingdigitalworldhumans}, UI-TARS-1.5-7B \citep{qin2025uitarspioneeringautomatedgui}, and UI-Venus-1.5-8B~\citep{venusteam2026uivenus15technicalreport}. For test-time reinforcement learning and the controlled auxiliary reward comparison, we use Qwen2.5-VL family as the base policy. We follow the standard point-based grounding protocol and report grounding accuracy (\%). 

\paragraph{Implementation details.}
Unless otherwise specified, GSVPO samples $K=8$ stochastic full-image proposals with temperature $T=1.0$. Local verification is performed using the same model, and the resulting group-relative self-verification advantages are applied as described in Section~\ref{sec:method}. In RQ1, model parameters remain frozen and we add $\beta A_{\mathrm{sv}}$ directly to the proposal logits before selecting the final coordinate. In RQ2, we adapt the policy for one epoch on ScreenSpot-V2 using only the GSVPO reward and no ground-truth coordinates. In RQ3, all three variants use the same 1,500 examples, initialization, rollout budget, optimizer, and decoding configuration. Additional implementation details, including logit scale $\beta$, are provided in Appendix~\ref{app:training_details}.

\begin{table*}
    \centering
    \vspace{-10pt}
    \scalebox{0.8}{
    \begin{tabular}{lcccccc}
    \hline
         & SS-Pro & SS-V2 & SS & MMB-GUI & OSW-G & OSW-G-R\\
        \hline
       \includegraphics[width=0.5cm,,valign=c]{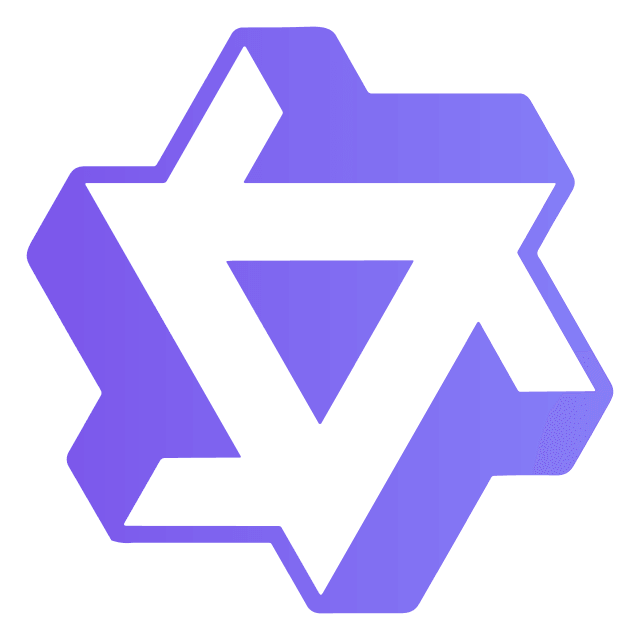} Qwen2.5-VL-3B \citep{bai2025qwen25vltechnicalreport} & 15.4 &  62.7&  55.0&  53.7&  29.6& 40.3\\
        + GSVPO & 33.2 &  64.4&  56.4&  63.8&  39.7& 53.6\\
        $\triangle$ Ours & +17.8 & +1.7 & +1.4 & +10.1 & +10.1 & +13.3\\
       \color{gray}  $\triangle$ GUI-RC \citep{du2025testtimereinforcementlearninggui} &\color{gray}  +3.4 & \color{gray} +2.5 & \color{gray} +1.5 &\color{gray}  - &\color{gray}  - &\color{gray}  -\\
        \hline
        \includegraphics[width=0.5cm,,valign=c]{qwen-color.png} Qwen2.5-VL-7B \citep{bai2025qwen25vltechnicalreport}&  26.9&  88.2&  84.6&  60.9&  33.9& 42.9\\
         +GSVPO&  50.2&  89.5&  84.9&  67.5&  45.9& 58.9\\
          $\triangle$ Ours & +23.3 & +1.3 & +0.3 & +6.6 & +12.0 & +16.0\\
            \color{gray}  $\triangle$ GUI-RC \citep{du2025testtimereinforcementlearninggui} &\color{gray}  +4.2 & \color{gray} +2.0 & \color{gray} +1.3 &\color{gray}  - &\color{gray}  - &\color{gray}  -\\
            \color{gray}  $\triangle$ UI-Zoomer \citep{tang2026uizoomeruncertaintydrivenadaptivezoomin} &\color{gray}  +13.4 & \color{gray} - & \color{gray} - &\color{gray}  - &\color{gray}  - &\color{gray}  -\\
          \hline
       \includegraphics[width=0.5cm,,valign=c]{qwen-color.png}  Qwen3.5-4B \citep{qwenteam2026qwen35omnitechnicalreport}& 59.5 & 93.7 &  90.3& 82.2 & 56.2& 67.4\\
        +GSVPO & 72.4 & 93.0 &  90.4& 85.8 &64.0&75.9 \\
           $\triangle$ Ours & +12.9 & -0.7 & +0.1 & +3.6 & +7.8 & +8.5\\
           \hline
       \includegraphics[width=0.5cm,,valign=c]{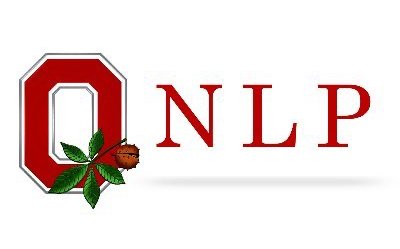} UGround-V1-7B \citep{gou2025navigatingdigitalworldhumans} & 31.7 &  89.5&  86.1&  69.2&36.4  & 47.2\\
         +GSVPO & 44.3 &  90.1&  86.8& 72.5 & 46.1 & 58.3\\
           $\triangle$ Ours & +12.6 & +0.6 & +0.7 & +3.3 & +9.7 & +11.1\\
             \color{gray}  $\triangle$ GUI-RC \citep{du2025testtimereinforcementlearninggui} &\color{gray}  +0.1 & \color{gray} +0.0 & \color{gray} +0.2 &\color{gray}  - &\color{gray}  - &\color{gray}  -\\
           \hline
          \includegraphics[width=0.5cm,,valign=c]{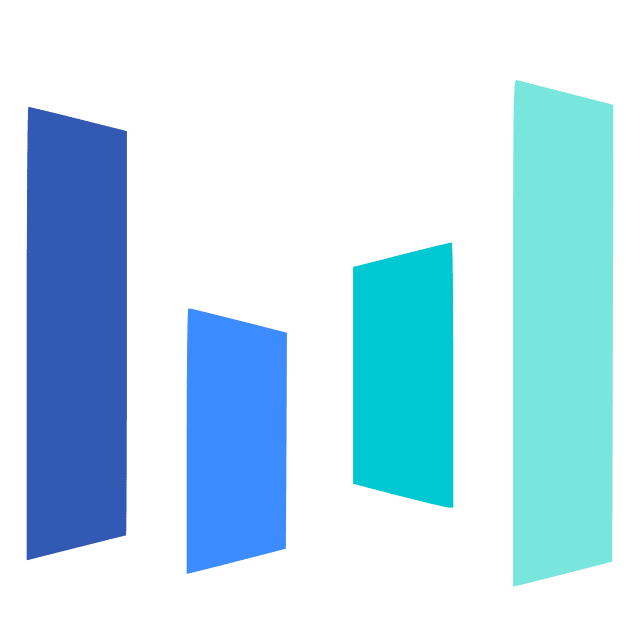} UI-TARS-1.5-7B \citep{qin2025uitarspioneeringautomatedgui} & 43.9 &  90.5&  88.5&  74.0&55.6  & 64.2\\
         +GSVPO & 56.6 &  90.1&  88.3& 74.7 & 60.1 & 68.8\\
         $\triangle$ Ours & +12.7 & -0.4 & -0.2 & +0.7 & +4.5 & +4.6\\
           \color{gray}  $\triangle$ GUI-RC \citep{du2025testtimereinforcementlearninggui} &\color{gray}  +0.3 & \color{gray} +1.0 & \color{gray} +0.8 &\color{gray}  - &\color{gray}  - &\color{gray}  -\\
           \color{gray}  $\triangle$ BAMI \citep{zhang2026bamitrainingfreebiasmitigation} &\color{gray}  +11.1 & \color{gray} +0.1 & \color{gray} - &\color{gray}  - &\color{gray}  - &\color{gray}  -\\
         \hline
         \includegraphics[width=0.5cm,,valign=c]{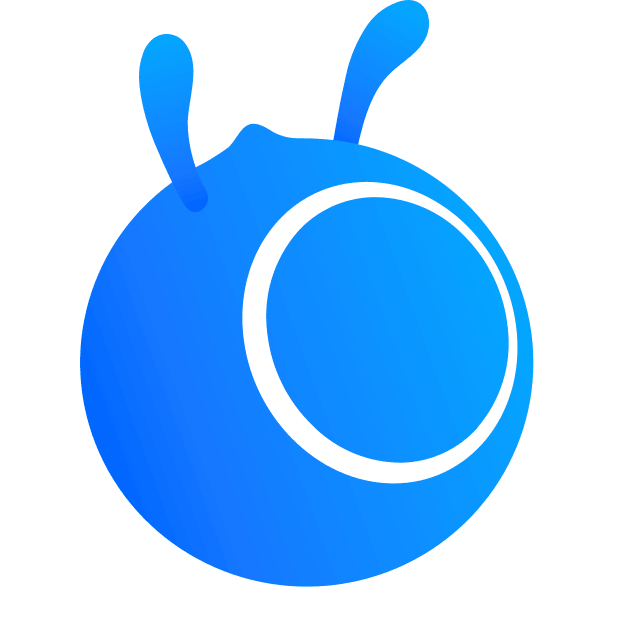} UI-Venus-1.5-8B \citep{venusteam2026uivenus15technicalreport} & 66.7 &  95.5&  93.5& 87.1 &  64.9& 73.2\\
         +GSVPO & 74.0 &  95.7&  93.4& 87.5 &  65.4&76.1 \\
         $\triangle$ Ours & +7.3 & +0.2& -0.1& +0.4 & +0.5& +2.9\\
         \hline
    \end{tabular}
}
    \caption{Performance improvements of different models across six benchmarks. SS-Pro, SS-V2, SS, MMB-GUI, OSW-G, and OSW-G-R denote ScreenSpot-Pro, ScreenSpot-V2, ScreenSpot, MMBench-GUI, OSWorld-G and OSWorld-G-Refined, and $\triangle$ denotes the improvement of each method relative to the baseline. All compared results are publicly reported, while baselines are reproduced under our unified setting.}
    \vspace{-15pt}
    \label{tab1}
\end{table*}

\subsection{RQ1: Training-Free Grounding via Logit Reweighting}
\label{sec:training_free_results}

To answer RQ1, we use the group-relative self-verification advantages to reweight the proposal logits and return the highest-scoring proposal. Table~\ref{tab1} shows improvements in 32 of 36 model-benchmark pairs, with a mean absolute gain of 6.03\%. The improvement is especially pronounced on the more challenging benchmarks. On ScreenSpot-Pro, GSVPO improves Qwen2.5-VL-3B and Qwen2.5-VL-7B by 17.8\% and 23.3\%, respectively; on OSWorld-G-R, the corresponding gains are 13.3\% and 16.0\%. The method also transfers across architectures: it improves UGround-V1-7B by up to 12.6\%, UI-TARS-1.5-7B by up to 12.7\%, and UI-Venus-1.5-8B by 7.3\% on ScreenSpot-Pro.

Gains are smaller on ScreenSpot and ScreenSpot-V2, where baseline accuracy reaches 95.5\%. Across these two benchmarks, GSVPO produces four small regressions of at most 0.7\%. This pattern suggests a ceiling effect: additional inference-time exploration is most useful when the original full-image policy is uncertain, while highly saturated benchmarks leave less room for correction. Overall, the consistent gains across model families and the absence of parameter updates support our central claim: cross-trajectory local verification rescues cases in which the model identifies the approximate target region but fails to click precisely, converting this self-knowledge into effective guidance signals. Consequently, the improvements are most pronounced for weak-precision-click models and more challenging benchmarks.

\subsection{RQ2: Label-Free Test-Time Reinforcement Learning}
\label{sec:ttrl_results}

At test time, GSVPO jointly updates all candidate click actions, including full-screenshot clicks and clicks conditioned on zoomed-in screenshots. We therefore evaluate both zoom-in and direct full-screenshot clicking. As shown in Table~\ref{tab2} ($\triangle$ Ours represent zoom-in click), one epoch of GSVPO-TTRL improves both Qwen2.5-VL-3B and Qwen2.5-VL-7B on every benchmark. The 3B model gains $8.4\%$ on the adaptation benchmark and an average of $12.7\%$ across all six benchmarks, with particularly large gains on ScreenSpot-Pro ($+13.4\%$), OSWorld-G ($+19.5\%$), and OSWorld-G-R ($+19.8\%$), despite receiving no updates from these datasets. The 7B model shows the same trend, achieving an average gain of $10.0\%$ and improvements of $16.6\%$, $18.4\%$, and $17.4\%$ on the same three benchmarks. 

The direct-click results (w/ Direct Click) further show that these gains are not attributable solely to test-time cropping or magnification: self-verification on enlarged regions provides effective trajectory-level training signals for clicking directly on the original screenshot--something prior work has overlooked. Thus, GSVPO-TTRL does not merely memorize the ScreenSpot-V2 distribution; it learns a transferable preference for precise and visually consistent target locations, yielding improvements on unseen benchmarks. Compared with GUI-RCPO and R-OPSD, GSVPO-TTRL is competitive on ScreenSpot-V2 and provides larger gains on the more challenging OSWorld benchmarks, supporting the effectiveness of label-free test-time adaptation and transfer.

\subsection{RQ3: GSVPO as a Standalone and Auxiliary Training Reward}
\label{sec:reward_comparison}

\begin{figure*}
    \centering
    \includegraphics[width=1\linewidth]{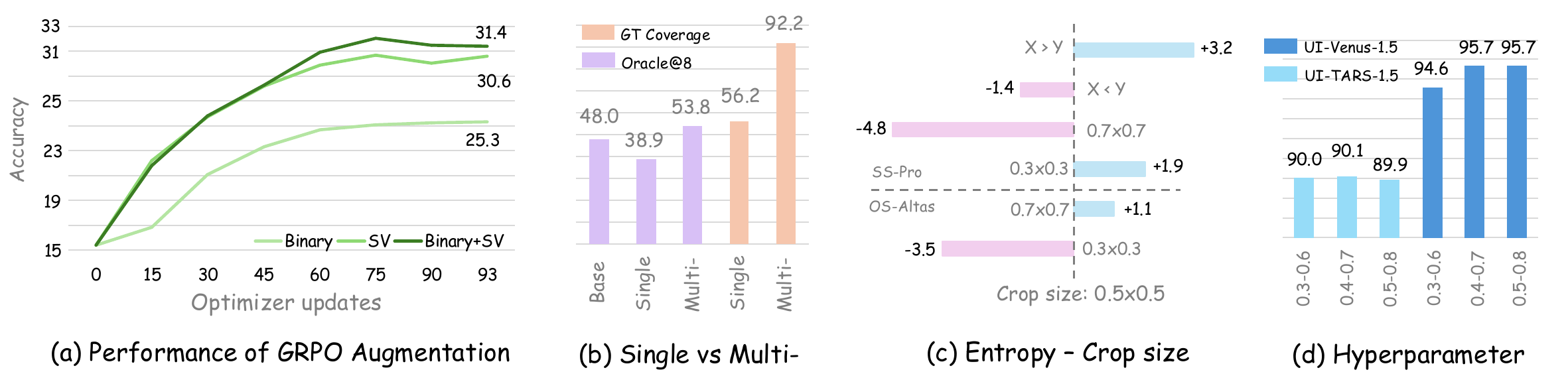}
\vspace{-10pt}
    \caption{(a) shows ScreenSpot-Pro accuracy of model checkpoints saved every 15 training steps. (b) shows the advantage of multi-view over single-view. (c) illustrates, through accuracy variation, how entropy magnitude and x-y axis differences regulate the crop box. (d) shows the effect of different total crop area ranges on the performance of strong grounding models.}
    \vspace{-10pt}
  \label{fig3}
\end{figure*}

Fig.~\ref{fig3}(a) shows that the label-free GSVPO reward alone consistently outperforms the conventional binary reward, reaching 30.6\% versus 25.3\% after 1,500 examples. The binary-only run improves initially but then saturates as an increasing fraction of groups become all-correct or all-wrong, eliminating within-group reward contrast. In contrast, GSVPO continues to assign graded advantages based on cross-trajectory spatial agreement and therefore preserves a useful learning signal even when binary hit outcomes are identical.

\begin{table*}
    \centering
    \scalebox{0.8}{
    \begin{tabular}{lcccccc}
    \hline
         & SS-Pro & SS-V2 & SS & MMB-GUI & OSW-G & OSW-G-R\\
        \hline
      \includegraphics[width=0.5cm,,valign=c]{qwen-color.png}  Qwen2.5-VL-3B \citep{bai2025qwen25vltechnicalreport} & 15.4 &  62.7&  55.0&  53.7&  29.6& 40.3\\
        + GSVPO-TTRL & 28.8 & 71.1 &  62.4&  61.3& 49.1 & 60.1\\
        $\triangle$ Ours & +13.4 & +8.4 &  +7.4&  +7.6& +19.5 & +19.8\\
        \color{gray}$\triangle$ GUI-RCPO \citep{du2025testtimereinforcementlearninggui} & \color{gray}+4.5 & \color{gray}+5.0 & \color{gray}+4.0 & \color{gray}+2.7 & \color{gray}+2.2 &\color{gray} +0.7\\
        \color{gray} $\triangle$ R-OPSD \citep{xuan2026testtimeselfevolvingguivisual} & \color{gray}+10.2 &\color{gray} +8.4& \color{gray}+7.6 & \color{gray}+9.1 & \color{gray}+5.5 &\color{gray} +2.0\\
        \color{gray} w/ Direct Click &\color{gray} +4.8 & \color{gray}+8.9& \color{gray}+6.9 & \color{gray}+1.0&\color{gray} +14.2& \color{gray}+12.9\\
        \hline
       \includegraphics[width=0.5cm,,valign=c]{qwen-color.png}  Qwen2.5-VL-7B \citep{bai2025qwen25vltechnicalreport}&  26.9&  88.2&  84.6&  60.9&  33.9& 42.9\\
         +GSVPO-TTRL& 43.5 & 89.4 &  86.1& 66.0 & 52.3 & 60.3\\
           $\triangle$ Ours & +16.6 & +1.2 &  +1.5& +5.1 & +18.4 & +17.4\\
        \color{gray} $\triangle$ GUI-RCPO \citep{du2025testtimereinforcementlearninggui} & \color{gray}+6.1 & \color{gray}+2.5 & \color{gray}+2.4 &\color{gray} - & \color{gray}- &\color{gray} -\\
         \color{gray}w/ Direct Click &\color{gray} +1.6 & \color{gray}+0.6& \color{gray}+1.3 &\color{gray} +0.8&\color{gray} +13.8&\color{gray} +13.1\\
        
         \hline
    \end{tabular}
}
    \caption{Results of label-free test-time reinforcement learning on ScreenSpot-V2, with evaluation across six GUI grounding benchmarks.}
    \vspace{-7pt}
    \label{tab2}
\end{table*}

Combining the two rewards produces the strongest performance, reaching 31.4\% and improving over GSVPO-only by 0.8\%. The two signals are therefore distinct rather than redundant: the binary reward supplies precise task supervision whenever a group contains both successful and unsuccessful clicks, whereas GSVPO provides dense relative structure among predictions and remains active for binary-degenerate groups. As shown in Fig.\ref{fig3}(a), when some samples begin to yield zero policy gradient under the binary reward in later training stages, the self-verified reward can further improve overall accuracy.

\subsection{Ablation Study and Hyperparameter Study}

\textbf{Effectiveness of cross-trajectory multi-view.} We conducted an eight-click rollout comparison on 1,000 OS-Atlas samples. In the first condition, we centered a $50\%\times50\%$ crop on the first click and constrained all subsequent eight clicks to this fixed region. In the second condition, we constructed a separate crop around each of the eight clicks and generated one additional click within each crop; these eight post-zoom clicks were used as the final predictions. For both conditions, we measured ground-truth coverage and oracle@8. As shown in Fig.~\ref{fig3}(b), cross-trajectory multi-view cropping achieves $92.2\%$ ground-truth coverage and $53.8\%$ oracle@8, whereas the single-view variant reaches only $56.2\%$ coverage and $38.9\%$ oracle@8, even below the $48.0\%$ obtained by eight direct clicks without cropping. To further isolate the role of cross-trajectory verification, we computed the advantage using only the distance between the first click and its post-zoom click within each individual trajectory. As shown in Table~\ref{tab3}, selecting the full-screen click with the highest single-trajectory consensus yields only $19.3\%$ accuracy on ScreenSpot-Pro, while selecting the corresponding zoom-in click achieves $26.1\%$. These results indicate that single-trajectory, single-view cropping at high temperature can readily exclude the ground-truth target from the crop region, leading to irrecoverable error propagation. Cross-trajectory multi-view cropping, although more expensive at inference time, mitigates this failure mode by providing diverse spatial perturbations and increasing the number of correct candidate clicks, thereby reducing the persistent errors associated with uncropped multi-click inference on the full screenshot.

\begin{wraptable}{r}{0.45\textwidth}
    \centering
    \vspace{-8pt}
    \scalebox{0.85}{
    \begin{tabular}{lc}
    \hline
         & SS-Pro\\
         \hline
          Qwen2.5-VL-3B (Baseline)& 15.4\\
           8 full-screenshot clicks in total & 14.7\\
       4-traj in total & 29.0\\
         Full-screenshot clicks as candidates& 18.2\\
       Zoom-in clicks as candidates& 33.1\\
        Single-traj full-screen click & 19.3\\
        Single-traj zoom-in click & 26.1\\
         \rowcolor{gray!18}  GSVPO& 33.2\\
        \hline
    \end{tabular}
    }
    \caption{Performance under different candidate points and different self-verification trajectory settings.}
    \vspace{-10pt}
    \label{tab3}
\end{wraptable}

\textbf{Effectiveness of entropy-regulated crop region.} We randomly selected 1,000 samples each from OS-Atlas and ScreenSpot-Pro, and examined how accuracy of Qwen2.5-VL-3B relates to entropy under varying crop sizes and x-y axis ratios as shown in Fig.\ref{fig3}(c). On ScreenSpot-Pro (high average entropy), 0.3×0.3 crops improve accuracy by 1.9\% over 0.5×0.5, while 0.7×0.7 drops by 4.8\% relative to 0.5×0.5; on OS-Atlas (low average entropy), the opposite trend holds. This matches their qualitative properties: ScreenSpot-Pro samples are harder with extremely small targets, so the benefits of greater magnification outweigh those of retaining more visual context. Moreover, on ScreenSpot-Pro, keeping the total area constant while reshaping according to x-y entropy differences and extending the crop along the axis in which the model is more uncertain improves accuracy by 3.2\%, while compressing along that axis drops it by 1.4\%.

\textbf{Performance improvement comes more from effective self-verification.} Under the training-free setting, using only the first full-screenshot click as the candidate while letting the zoom-in click contribute solely to reward computation still slightly improves accuracy to 18.2\% on ScreenSpot-Pro, whereas using only the second zoom-in click as the candidate raises accuracy to 33.1\%, almost matching the original GSVPO setting with all points as candidates as shown in  Table\ref{tab3}. This shows that for extremely small target tasks like ScreenSpot-Pro, candidates after magnification-based self-verification are more accurate and can rescue samples that already know the approximate location, suggesting that limited spatial precision is one important source of error for the evaluated model. To determine whether these gains arise from self-verification rather than simply from generating more candidates at a higher inference cost, we tested performance with only 4 trajectories and 8 clicks in total (4 full-screenshot clicks and 4 self-verification clicks). Results show that accuracy on ScreenSpot-Pro reaches 29.0\%, close to the full GSVPO result, whereas considering only 8 full-screenshot clicks drops accuracy to 14.7\%—the self-consistency from full screenshots instead introduces potentially erroneous minority trajectories that mislead clicks that should have hit.

\textbf{Hyperparameter analysis of the crop region.} We test the effect of different area constraint ranges. As shown in Fig.\ref{fig3}(d), an area ratio of 0.3–0.5 means the crop occupies 0.3–0.5 of the full-screenshot and varies with entropy. Strong grounding models such as UI-TARS-1.5-7B and UI-Venus-1.5-8B show minimal performance variation on ScreenSpot-V2, whereas in Fig.\ref{fig3}(c), crop ratio has a more pronounced impact on the weak grounding model Qwen2.5. This may be because the effect of crop area stems more from providing evidence for uncertain clicks, specifically, the difference between the fine-grained clicking and the full-screenshot clicking; weak models are more susceptible to visual context fluctuations, and precision level plays a significant role in correcting erroneous clicks. For such models, balancing precision and context is crucial.

\section{Conclusion}

We presented GSVPO, a group-relative self-verified policy optimization framework for label-free GUI grounding. GSVPO uses cross-trajectory local verification to construct label-free rewards that can distinguish candidates even when binary grounding rewards are identical. Specifically, it turns multiple global proposals into additional local observations, adapts the verification window to coordinate uncertainty, and derives an auxiliary reward from the spatial mutual agreement among candidates. Across training-free inference, label-free test-time adaptation, and reward-augmented policy optimization, experiments show consistent gains across models and benchmarks.

\subsection*{AI use statement}

In this work, we used generative AI tools for provide critical ingredients for proving mathematical claims, assist in the writing of proofs, assist with translation.
We have not used generative AI tools for the rest of the required disclosure tasks like data generation are not applicable to this work.
Additionally, we used generative AI tools for create or edit software code, draft parts of a research paper. We have reviewed all AI-assisted work. For our two main uses of AI tools: code rewriting and paper drafting and polishing, we conducted detailed reviews respectively. One author carefully read the rewritten code to ensure it is valid and consistent with the design described in the paper, and four authors carefully reviewed the polished text to ensure there is no fabricated content, and verified the formulas and theoretical analysis in detail. We take responsibility for the final content of this work, including text, claims or artifacts produced with the aid of generative AI.

\subsection*{Ethics statement}

Our work complies with ethical guidelines. All data involved in our research are open-source public data that have undergone reasonable privacy and security review, and these data are publicly accessible. In addition, our research does not involve any illegal, discriminatory, violent, or otherwise harmful impacts, and contains no harmful views.

\subsection*{Reproducibility statement}

The implementation of GSVPO conforms to the design and steps described in the main text. In Appendix\ref{app:training_details}, we provide in detail all information needed for reproduction, including parameter designs, training designs, and decoding settings. In addition, we clearly specify all data sources and processing methods in the paper. Furthermore, for training-free GSVPO and GSVPO-TTRL, we provide clear algorithm pseudocode in the appendix.

\bibliography{iclr2027_conference}

@article{hu2026toolcua,
  title={ToolCUA: Towards Optimal GUI-Tool Path Orchestration for Computer Use Agents},
  author={Hu, Xuhao and Zhang, Xi and Xu, Haiyang and Qiao, Kyle and Yang, Jingyi and Huang, Xuanjing and Shao, Jing and Yan, Ming and Ye, Jieping},
  journal={arXiv preprint arXiv:2605.12481},
  year={2026},
  url={https://arxiv.org/abs/2605.12481}
}

@article{guo2025deepseek,
  title={Deepseek-r1: Incentivizing reasoning capability in llms via reinforcement learning},
  author={Guo, Daya and Yang, Dejian and Zhang, Haowei and Song, Junxiao and Wang, Peiyi and Zhu, Qihao and Xu, Runxin and Zhang, Ruoyu and Ma, Shirong and Bi, Xiao and others},
  journal={arXiv preprint arXiv:2501.12948},
  year={2025},
  url={https://arxiv.org/abs/2501.12948}
}

@article{luo2025gui,
  title={Gui-r1: A generalist r1-style vision-language action model for gui agents},
  author={Luo, Run and Wang, Lu and He, Wanwei and Chen, Longze and Li, Jiaming and Xia, Xiaobo},
  journal={arXiv preprint arXiv:2504.10458},
  year={2025},
  url={https://arxiv.org/abs/2504.10458}
}

@inproceedings{lu2026ui,
  title={Ui-r1: Enhancing efficient action prediction of gui agents by reinforcement learning},
  author={Lu, Zhengxi and Chai, Yuxiang and Guo, Yaxuan and Yin, Xi and Liu, Liang and Wang, Hao and Xiao, Han and Ren, Shuai and Zhao, Pengxiang and Liu, Guangyi and others},
  booktitle={Proceedings of the AAAI Conference on Artificial Intelligence},
  volume={40},
  number={21},
  pages={17608--17616},
  year={2026},
  url={https://arxiv.org/abs/2503.21620}
}

@article{zhou2026gui,
  title={Gui-g1: Understanding r1-zero-like training for visual grounding in gui agents},
  author={Zhou, Yuqi and Dai, Sunhao and Wang, Shuai and Zhou, Kaiwen and Jia, Qinglin and Xu, Jun},
  journal={Advances in Neural Information Processing Systems},
  volume={38},
  pages={95683--95705},
  year={2026},
  url={https://arxiv.org/abs/2505.15810}
}

@misc{li2026guic2coarsetofineguigrounding,
      title={GUI-C$^2$: Coarse-to-Fine GUI Grounding via Difficulty-Aware Reinforcement Learning}, 
      author={Junlong Li and Chao Hao and Lap-Pui Chau and Yi Wang},
      year={2026},
      eprint={2605.30884},
      archivePrefix={arXiv},
      primaryClass={cs.CV},
      url={https://arxiv.org/abs/2605.30884}, 
}

@article{liu2025infigui,
  title={Infigui-r1: Advancing multimodal gui agents from reactive actors to deliberative reasoners},
  author={Liu, Yuhang and Li, Pengxiang and Xie, Congkai and Hu, Xavier and Han, Xiaotian and Zhang, Shengyu and Yang, Hongxia and Wu, Fei},
  journal={arXiv preprint arXiv:2504.14239},
  year={2025},
  url={https://arxiv.org/abs/2504.14239}
}

@misc{bai2025qwen25vltechnicalreport,
      title={Qwen2.5-VL Technical Report}, 
      author={Shuai Bai and Keqin Chen and Xuejing Liu and Jialin Wang and Wenbin Ge and Sibo Song and Kai Dang and Peng Wang and Shijie Wang and Jun Tang and Humen Zhong and Yuanzhi Zhu and Mingkun Yang and Zhaohai Li and Jianqiang Wan and Pengfei Wang and Wei Ding and Zheren Fu and Yiheng Xu and Jiabo Ye and Xi Zhang and Tianbao Xie and Zesen Cheng and Hang Zhang and Zhibo Yang and Haiyang Xu and Junyang Lin},
      year={2025},
      eprint={2502.13923},
      archivePrefix={arXiv},
      primaryClass={cs.CV},
      url={https://arxiv.org/abs/2502.13923}, 
}

@misc{wu2024osatlasfoundationactionmodel,
      title={OS-ATLAS: A Foundation Action Model for Generalist GUI Agents}, 
      author={Zhiyong Wu and Zhenyu Wu and Fangzhi Xu and Yian Wang and Qiushi Sun and Chengyou Jia and Kanzhi Cheng and Zichen Ding and Liheng Chen and Paul Pu Liang and Yu Qiao},
      year={2024},
      eprint={2410.23218},
      archivePrefix={arXiv},
      primaryClass={cs.CL},
      url={https://arxiv.org/abs/2410.23218}, 
}

@misc{qin2025uitarspioneeringautomatedgui,
      title={UI-TARS: Pioneering Automated GUI Interaction with Native Agents}, 
      author={Yujia Qin and Yining Ye and Junjie Fang and Haoming Wang and Shihao Liang and Shizuo Tian and Junda Zhang and Jiahao Li and Yunxin Li and Shijue Huang and Wanjun Zhong and Kuanye Li and Jiale Yang and Yu Miao and Woyu Lin and Longxiang Liu and Xu Jiang and Qianli Ma and Jingyu Li and Xiaojun Xiao and Kai Cai and Chuang Li and Yaowei Zheng and Chaolin Jin and Chen Li and Xiao Zhou and Minchao Wang and Haoli Chen and Zhaojian Li and Haihua Yang and Haifeng Liu and Feng Lin and Tao Peng and Xin Liu and Guang Shi},
      year={2025},
      eprint={2501.12326},
      archivePrefix={arXiv},
      primaryClass={cs.AI},
      url={https://arxiv.org/abs/2501.12326}, 
}

@misc{gou2025navigatingdigitalworldhumans,
      title={Navigating the Digital World as Humans Do: Universal Visual Grounding for GUI Agents}, 
      author={Boyu Gou and Ruohan Wang and Boyuan Zheng and Yanan Xie and Cheng Chang and Yiheng Shu and Huan Sun and Yu Su},
      year={2025},
      eprint={2410.05243},
      archivePrefix={arXiv},
      primaryClass={cs.AI},
      url={https://arxiv.org/abs/2410.05243}, 
}

@misc{wu2025dimoguiadvancingtesttimescaling,
      title={DiMo-GUI: Advancing Test-time Scaling in GUI Grounding via Modality-Aware Visual Reasoning}, 
      author={Hang Wu and Hongkai Chen and Yujun Cai and Chang Liu and Qingwen Ye and Ming-Hsuan Yang and Yiwei Wang},
      year={2025},
      eprint={2507.00008},
      archivePrefix={arXiv},
      primaryClass={cs.AI},
      url={https://arxiv.org/abs/2507.00008}, 
}

@misc{tang2026uizoomeruncertaintydrivenadaptivezoomin,
      title={UI-Zoomer: Uncertainty-Driven Adaptive Zoom-In for GUI Grounding}, 
      author={Fei Tang and Bofan Chen and Zhengxi Lu and Tongbo Chen and Songqin Nong and Tao Jiang and Wenhao Xu and Weiming Lu and Jun Xiao and Yueting Zhuang and Yongliang Shen},
      year={2026},
      eprint={2604.14113},
      archivePrefix={arXiv},
      primaryClass={cs.CV},
      url={https://arxiv.org/abs/2604.14113}, 
}

@misc{du2025testtimereinforcementlearninggui,
      title={Test-Time Reinforcement Learning for GUI Grounding via Region Consistency}, 
      author={Yong Du and Yuchen Yan and Fei Tang and Zhengxi Lu and Chang Zong and Weiming Lu and Shengpei Jiang and Yongliang Shen},
      year={2025},
      eprint={2508.05615},
      archivePrefix={arXiv},
      primaryClass={cs.CV},
      url={https://arxiv.org/abs/2508.05615}, 
}

@misc{zhang2026bamitrainingfreebiasmitigation,
      title={BAMI: Training-Free Bias Mitigation in GUI Grounding}, 
      author={Borui Zhang and Bo Zhang and Bo Wang and Wenzhao Zheng and Yuhao Cheng and Liang Tang and Yiqiang Yan and Jie Zhou and Jiwen Lu},
      year={2026},
      eprint={2605.06664},
      archivePrefix={arXiv},
      primaryClass={cs.CV},
      url={https://arxiv.org/abs/2605.06664}, 
}

@misc{xuan2026testtimeselfevolvingguivisual,
      title={Test-Time Self-Evolving GUI Visual Grounding via Reflection-Guided On-Policy Self-Distillation}, 
      author={Shiyu Xuan and Zechao Li},
      year={2026},
      eprint={2608.11191},
      archivePrefix={arXiv},
      primaryClass={cs.CV},
      url={https://arxiv.org/abs/2608.11191}, 
}

@article{hoeffding1963probability,
  title={Probability inequalities for sums of bounded random variables},
  author={Hoeffding, Wassily},
  journal={Journal of the American statistical association},
  volume={58},
  number={301},
  pages={13--30},
  year={1963},
  publisher={Taylor \& Francis},
  url={https://link.springer.com/chapter/10.1007/978-1-4612-0865-5_26}
}

@misc{li2025screenspotproguigroundingprofessional,
      title={ScreenSpot-Pro: GUI Grounding for Professional High-Resolution Computer Use}, 
      author={Kaixin Li and Ziyang Meng and Hongzhan Lin and Ziyang Luo and Yuchen Tian and Jing Ma and Zhiyong Huang and Tat-Seng Chua},
      year={2025},
      eprint={2504.07981},
      archivePrefix={arXiv},
      primaryClass={cs.CV},
      url={https://arxiv.org/abs/2504.07981}, 
}

@misc{cheng2024seeclickharnessingguigrounding,
      title={SeeClick: Harnessing GUI Grounding for Advanced Visual GUI Agents}, 
      author={Kanzhi Cheng and Qiushi Sun and Yougang Chu and Fangzhi Xu and Yantao Li and Jianbing Zhang and Zhiyong Wu},
      year={2024},
      eprint={2401.10935},
      archivePrefix={arXiv},
      primaryClass={cs.HC},
      url={https://arxiv.org/abs/2401.10935}, 
}

@misc{wang2025mmbenchguihierarchicalmultiplatformevaluation,
      title={MMBench-GUI: Hierarchical Multi-Platform Evaluation Framework for GUI Agents}, 
      author={Xuehui Wang and Zhenyu Wu and JingJing Xie and Zichen Ding and Bowen Yang and Zehao Li and Zhaoyang Liu and Qingyun Li and Xuan Dong and Zhe Chen and Weiyun Wang and Xiangyu Zhao and Jixuan Chen and Haodong Duan and Tianbao Xie and Chenyu Yang and Shiqian Su and Yue Yu and Yuan Huang and Yiqian Liu and Xiao Zhang and Yanting Zhang and Xiangyu Yue and Weijie Su and Xizhou Zhu and Wei Shen and Jifeng Dai and Wenhai Wang},
      year={2025},
      eprint={2507.19478},
      archivePrefix={arXiv},
      primaryClass={cs.CV},
      url={https://arxiv.org/abs/2507.19478}, 
}

@misc{xie2025scalingcomputerusegroundinguser,
      title={Scaling Computer-Use Grounding via User Interface Decomposition and Synthesis}, 
      author={Tianbao Xie and Jiaqi Deng and Xiaochuan Li and Junlin Yang and Haoyuan Wu and Jixuan Chen and Wenjing Hu and Xinyuan Wang and Yuhui Xu and Zekun Wang and Yiheng Xu and Junli Wang and Doyen Sahoo and Tao Yu and Caiming Xiong},
      year={2025},
      eprint={2505.13227},
      archivePrefix={arXiv},
      primaryClass={cs.AI},
      url={https://arxiv.org/abs/2505.13227}, 
}

@misc{qwenteam2026qwen35omnitechnicalreport,
      title={Qwen3.5-Omni Technical Report}, 
      author={Qwen Team},
      year={2026},
      eprint={2604.15804},
      archivePrefix={arXiv},
      primaryClass={cs.CL},
      url={https://arxiv.org/abs/2604.15804}, 
}

@misc{venusteam2026uivenus15technicalreport,
      title={UI-Venus-1.5 Technical Report}, 
      author={Venus Team and Changlong Gao and Zhangxuan Gu and Yulin Liu and Xinyu Qiu and Shuheng Shen and Yue Wen and Tianyu Xia and Zhenyu Xu and Zhengwen Zeng and Beitong Zhou and Xingran Zhou and Weizhi Chen and Sunhao Dai and Jingya Dou and Yichen Gong and Yuan Guo and Zhenlin Guo and Feng Li and Qian Li and Jinzhen Lin and Yuqi Zhou and Linchao Zhu and Liang Chen and Zhenyu Guo and Changhua Meng and Weiqiang Wang},
      year={2026},
      eprint={2602.09082},
      archivePrefix={arXiv},
      primaryClass={cs.CV},
      url={https://arxiv.org/abs/2602.09082}, 
}

@misc{bai2021uibertlearninggenericmultimodal,
      title={UIBert: Learning Generic Multimodal Representations for UI Understanding}, 
      author={Chongyang Bai and Xiaoxue Zang and Ying Xu and Srinivas Sunkara and Abhinav Rastogi and Jindong Chen and Blaise Aguera y Arcas},
      year={2021},
      eprint={2107.13731},
      archivePrefix={arXiv},
      primaryClass={cs.CV},
      url={https://arxiv.org/abs/2107.13731}, 
}

@misc{shao2024deepseekmathpushinglimitsmathematical,
      title={DeepSeekMath: Pushing the Limits of Mathematical Reasoning in Open Language Models}, 
      author={Zhihong Shao and Peiyi Wang and Qihao Zhu and Runxin Xu and Junxiao Song and Xiao Bi and Haowei Zhang and Mingchuan Zhang and Y. K. Li and Y. Wu and Daya Guo},
      year={2024},
      eprint={2402.03300},
      archivePrefix={arXiv},
      primaryClass={cs.CL},
      url={https://arxiv.org/abs/2402.03300}, 
}

@misc{chen2026guieyestoolaugmentedperceptionvisual,
      title={GUI-Eyes: Tool-Augmented Perception for Visual Grounding in GUI Agents}, 
      author={Chen Chen and Jiawei Shao and Dakuan Lu and Haoyi Hu and Xiangcheng Liu and Hantao Yao and Wu Liu},
      year={2026},
      eprint={2601.09770},
      archivePrefix={arXiv},
      primaryClass={cs.AI},
      url={https://arxiv.org/abs/2601.09770}, 
}

@misc{zhao2026learningguigroundingspatial,
      title={Learning GUI Grounding with Spatial Reasoning from Visual Feedback}, 
      author={Yu Zhao and Wei-Ning Chen and Huseyin Atahan Inan and Samuel Kessler and Lu Wang and Lukas Wutschitz and Fangkai Yang and Chaoyun Zhang and Pasquale Minervini and Saravan Rajmohan and Robert Sim},
      year={2026},
      eprint={2509.21552},
      archivePrefix={arXiv},
      primaryClass={cs.CV},
      url={https://arxiv.org/abs/2509.21552}, 
}

@article{Sager_2026,
   title={A Comprehensive Survey of Agents for Computer Use: Foundations, Challenges, and Future Directions},
   volume={85},
   ISSN={1076-9757},
   url={http://dx.doi.org/10.1613/jair.1.19490},
   DOI={10.1613/jair.1.19490},
   journal={Journal of Artificial Intelligence Research},
   publisher={AI Access Foundation},
   author={Sager, Pascal J. and Meyer, Benjamin and Yan, Peng and Von Wartburg-Kottler, Rebekka and Etaiwi, Layan and Enayati, Aref and Nobel, Gabriel and Abdulkadir, Ahmed and Grewe, Benjamin F. and Stadelmann, Thilo},
   year={2026},
   month=Mar }

@misc{yuan2025enhancingvisualgroundinggui,
      title={Enhancing Visual Grounding for GUI Agents via Self-Evolutionary Reinforcement Learning}, 
      author={Xinbin Yuan and Jian Zhang and Kaixin Li and Zhuoxuan Cai and Lujian Yao and Jie Chen and Enguang Wang and Qibin Hou and Jinwei Chen and Peng-Tao Jiang and Bo Li},
      year={2025},
      eprint={2505.12370},
      archivePrefix={arXiv},
      primaryClass={cs.AI},
      url={https://arxiv.org/abs/2505.12370}, 
}

@misc{lee2025reguidedataefficientgui,
      title={ReGUIDE: Data Efficient GUI Grounding via Spatial Reasoning and Search}, 
      author={Hyunseok Lee and Jeonghoon Kim and Beomjun Kim and Jihoon Tack and Chansong Jo and Jaehong Lee and Cheonbok Park and Sookyo In and Jinwoo Shin and Kang Min Yoo},
      year={2025},
      eprint={2505.15259},
      archivePrefix={arXiv},
      primaryClass={cs.LG},
      url={https://arxiv.org/abs/2505.15259}, 
}

@misc{hao2025uncertaintyawareguiagentadaptive,
      title={Uncertainty-Aware GUI Agent: Adaptive Perception through Component Recommendation and Human-in-the-Loop Refinement}, 
      author={Chao Hao and Shuai Wang and Kaiwen Zhou},
      year={2025},
      eprint={2508.04025},
      archivePrefix={arXiv},
      primaryClass={cs.AI},
      url={https://arxiv.org/abs/2508.04025}, 
}

@misc{nguyen2025improvedguigroundingiterative,
      title={Improved GUI Grounding via Iterative Narrowing}, 
      author={Anthony Nguyen},
      year={2025},
      eprint={2411.13591},
      archivePrefix={arXiv},
      primaryClass={cs.CV},
      url={https://arxiv.org/abs/2411.13591}, 
}

@misc{li2026justintimereinforcementlearningcontinual,
      title={Just-In-Time Reinforcement Learning: Continual Learning in LLM Agents Without Gradient Updates}, 
      author={Yibo Li and Zijie Lin and Ailin Deng and Xuan Zhang and Yufei He and Shuo Ji and Tri Cao and Bryan Hooi},
      year={2026},
      eprint={2601.18510},
      archivePrefix={arXiv},
      primaryClass={cs.LG},
      url={https://arxiv.org/abs/2601.18510}, 
}

@misc{zuo2025ttrltesttimereinforcementlearning,
      title={TTRL: Test-Time Reinforcement Learning}, 
      author={Yuxin Zuo and Kaiyan Zhang and Li Sheng and Shang Qu and Ganqu Cui and Xuekai Zhu and Haozhan Li and Yuchen Zhang and Xinwei Long and Ermo Hua and Biqing Qi and Youbang Sun and Zhiyuan Ma and Lifan Yuan and Ning Ding and Bowen Zhou},
      year={2025},
      eprint={2504.16084},
      archivePrefix={arXiv},
      primaryClass={cs.CL},
      url={https://arxiv.org/abs/2504.16084}, 
}

@misc{liu2025infiguig1advancingguigrounding,
      title={InfiGUI-G1: Advancing GUI Grounding with Adaptive Exploration Policy Optimization}, 
      author={Yuhang Liu and Zeyu Liu and Shuanghe Zhu and Pengxiang Li and Congkai Xie and Jiasheng Wang and Xavier Hu and Xiaotian Han and Jianbo Yuan and Xinyao Wang and Shengyu Zhang and Hongxia Yang and Fei Wu},
      year={2025},
      eprint={2508.05731},
      archivePrefix={arXiv},
      primaryClass={cs.AI},
      url={https://arxiv.org/abs/2508.05731}, 
}

@misc{pei2026adazoomguiadaptivezoombasedgui,
      title={AdaZoom-GUI: Adaptive Zoom-based GUI Grounding with Instruction Refinement}, 
      author={Siqi Pei and Liang Tang and Tiaonan Duan and Long Chen and Shuxian Li and Kaer Huang and Yanzhe Jing and Yiqiang Yan and Bo Zhang and Chenghao Jiang and Borui Zhang and Jiwen Lu},
      year={2026},
      eprint={2603.17441},
      archivePrefix={arXiv},
      primaryClass={cs.CV},
      url={https://arxiv.org/abs/2603.17441}, 
}

@misc{liu2026drsguidynamicregionsearch,
      title={DRS-GUI: Dynamic Region Search for Training-Free GUI Grounding}, 
      author={Yichao Liu and Huawen Shen and Liu Yu and Shiyu Liu and Zeyu Chen and Yu Zhou},
      year={2026},
      eprint={2605.15542},
      archivePrefix={arXiv},
      primaryClass={cs.AI},
      url={https://arxiv.org/abs/2605.15542}, 
}

@article{yu2026dapo,
  title={Dapo: An open-source llm reinforcement learning system at scale},
  author={Yu, Qiying and Zhang, Zheng and Zhu, Ruofei and Yuan, Yufeng and Zuo, Xiaochen and Yue, Yu and Dai, Weinan and Fan, Tiantian and Liu, Gaohong and Liu, Lingjun and others},
  journal={Advances in Neural Information Processing Systems},
  volume={38},
  pages={113222--113244},
  year={2026},
  url={https://proceedings.neurips.cc/paper_files/paper/2025/hash/a4277440d50f1f15d2cb4c14f7e0c0d2-Abstract-Conference.html}
}

@inproceedings{liu2026learning,
  title={Learning from Reliable Negatives: Confidence-Anchored Test-Time Adaptation for GUI Grounding},
  author={Liu, Yizhou and Tang, Fei and Yan, Yuchen and Lu, Zhengxi and Nong, Songqin and Jiang, Tao and Xu, Wenhao and Zhang, Wenqi and Lu, Weiming and Xiao, Jun and others},
  booktitle={European Conference on Computer Vision},
  pages={227--244},
  year={2026},
  organization={Springer},
  url={https://link.springer.com/chapter/10.1007/978-3-032-37029-7_14}
}

@inproceedings{li2026role,
  title={The role of entropy in visual grounding: Analysis and optimization},
  author={Li, Shuo and Sun, Jiajun and Zhang, Zhihao and Fan, Xiaoran and Jin, Senjie and Li, Hui and Yang, Yuming and Ye, Junjie and Shen, Lixing and Ji, Tao and others},
  booktitle={Findings of the Association for Computational Linguistics: EMNLP 2026},
  pages={27406--27427},
  year={2026},
  url={https://aclanthology.org/2026.findings-emnlp.1296/}
}

@inproceedings{luo2025task,
  title={Task-Aware Resolution Optimization for Visual Large Language Models},
  author={Luo, Weiqing and Tan, Zhen and Li, Yifan and Zhao, Xinyu and Lee, Kwonjoon and Dariush, Behzad and Chen, Tianlong},
  booktitle={Proceedings of the 2025 Conference on Empirical Methods in Natural Language Processing},
  pages={15767--15781},
  year={2025},
  url={https://aclanthology.org/2025.emnlp-main.795/}
}

@inproceedings{gropl2026entropy,
  title={Entropy-Gradient Grounding: Training-Free Evidence Retrieval in Vision-Language Models},
  author={Gr{\"o}pl, Marcel and Jung, Jaewoo and Kim, Seungryong and Pollefeys, Marc and Hong, Sunghwan},
  booktitle={European Conference on Computer Vision},
  pages={564--580},
  year={2026},
  organization={Springer},
  url={https://link.springer.com/chapter/10.1007/978-3-032-37595-7_31}
}
\bibliographystyle{iclr2027_conference}

\appendix
\section{Appendix}

\subsection{Theoretical analysis of cross-trajectory self-verification}
\label{app:gsvpo_theory}

We formalize the intuition in Section~\ref{sec:method_theory_summary}. Fix an
input $x$ and let $a^\star\in[0,1]^2$ be its unobserved target location. A
verification point is modeled as
\begin{equation}
 V\sim \rho\,\mathcal N(a^\star,\Sigma_v)+(1-\rho)Q_{\rm out},
 \qquad 0<\rho\leq 1,
 \label{eq:app_mixture}
\end{equation}
where successful local observations are concentrated around $a^\star$ and
$Q_{\rm out}$ describes failed or distractor verifications. The assumption
does not require every trajectory to succeed; it only requires successful
observations to be more concentrated than failures. Let
$k_\sigma(u,v)=\exp(-\lVert u-v\rVert_2^2/(2\sigma^2))$ and define the
population score
\begin{equation}
 m(u)=\mathbb E_V[k_\sigma(u,V)].
 \label{eq:app_population}
\end{equation}

\paragraph{Proposition 1 (latent-target recovery).}
Under Eq.~\eqref{eq:app_mixture},
\begin{equation}
 m(u)=\rho c\exp\!\left[-\frac12(u-a^\star)^\top
 (\Sigma_v+\sigma^2I)^{-1}(u-a^\star)\right]
 +(1-\rho)b(u),
 \label{eq:app_population_closed}
\end{equation}
where
\begin{equation}
 c=\left|I+\Sigma_v/\sigma^2\right|^{-1/2},\qquad
 b(u)=\mathbb E_{V\sim Q_{\rm out}}[k_\sigma(u,V)].
 \label{eq:app_constants}
\end{equation}
If $b(u)$ is constant, $m(u)$ is uniquely maximized at $a^\star$. More
generally, if the variation of $(1-\rho)b(u)$ is smaller than the decrease of
the Gaussian term outside a neighborhood $\mathcal N(a^\star)$, every
maximizer of $m$ lies in that neighborhood.

\paragraph{Proof.}
The Gaussian component is the convolution of the verification Gaussian with
the kernel Gaussian. The standard Gaussian convolution identity yields the
first term of Eq.~\eqref{eq:app_population_closed}, whose unique maximum is
$u=a^\star$. A uniform outlier component contributes a constant and hence
does not change the maximizer. For a non-uniform component, the maximizer can
move only by the amount of the outlier perturbation; the stated margin
condition ensures that this perturbation cannot overcome the decrease of the
concentrated component outside $\mathcal N(a^\star)$. 

\paragraph{Proposition 2 (finite-group concentration).}
For $K+1$ conditionally independent verification points
$V_0,\ldots,V_K$, define
\begin{equation}
 \widehat R_{K}(u)=\frac{1}{K+1}\sum_{j=0}^{K}k_\sigma(u,V_j).
 \label{eq:app_empirical}
\end{equation}
Since $k_\sigma\in[0,1]$, Hoeffding's inequality gives, for any $\delta>0$,
\begin{equation}
 \Pr\left(\left|\widehat R_K(u)-m(u)\right|\geq\delta\right)
 \leq 2\exp\!\left(-2(K+1)\delta^2\right).
 \label{eq:app_hoeffding}
\end{equation}
For candidates $u_+$ and $u_-$ with population gap
$m(u_+)-m(u_-)=\Delta>0$,
\begin{equation}
 \Pr\left(\widehat R_K(u_+)\leq\widehat R_K(u_-)\right)
 \leq 2\exp\!\left(-\frac{(K+1)\Delta^2}{2}\right).
 \label{eq:app_ordering}
\end{equation}

\paragraph{Proof.}
Apply Eq.~\eqref{eq:app_hoeffding} with $\delta=\Delta/2$ to each candidate
and use a union bound. An empirical ordering reversal implies that at least
one of the two estimates deviates from its population value by at least
$\Delta/2$, giving Eq.~\eqref{eq:app_ordering} after a union bound.

\paragraph{Implication for GSVPO.}
A single-trajectory score
$k_\sigma(a_i,v_i)$ can be large when a proposal reproduces its own error and
therefore cannot separate a correct attractor from a trajectory-specific one.
Cross-trajectory aggregation estimates the shared density $m(u)$ instead. By
Proposition~1, the concentrated successful component pulls the population
maximum toward the latent target; by Proposition~2, the probability that a
finite group reverses the ordering of two candidates decreases exponentially in
the number of verification trajectories. This is the formal basis for using
$A_{\rm sv}$ as a continuous, label-free group-relative learning signal.

\paragraph{Scope and failure mode.}
The propositions require that a non-zero fraction of local verifications be
more concentrated near the latent target than the outlier component. They do
not guarantee recovery when all global proposals and their local refinements
collapse onto a common distractor: in that case the empirical verification
density itself has its largest mode at the distractor. This is an intrinsic
identifiability limitation of label-free consensus, not a contradiction of the
method. Cross-trajectory verification reduces the risk of isolated or
trajectory-specific errors, while proposal diversity and entropy-adaptive
windows determine whether at least some trajectories escape a shared failure.

\subsection{Details in Experimental Setting}
\label{app:training_details}

In train-free inference setting (\textbf{RQ1}), the coordinate generation uses at most 32 new tokens and an image budget of 99,999,999 pixels. The crop window is determined from the greedy prediction’s coordinate-token entropy: its area is linearly adapted within $0.04,0.25$ for ScreenSpot-Pro, OSWorld-G, and OSWorld-G-R (ScreenSpot-V2, ScreenSpot, and MMBench-GUI are set to $0.4,0.7$ since they have bigger targets), while its aspect ratio follows the entropy ratio with exponent $0.25$; crop side lengths are clipped to $0.10,0.85$. The spatial-consensus kernel uses the relative bandwidth $\sigma_0=k\max(w,h)$ with $k=0.1$. Candidate sequence scores are reweighted by $z_i'=z_i+\beta A_{\mathrm{sv}}(u_i)$, with $\beta=1.0$ by default, and the final prediction is selected from the complete candidate pool. Seed is set to 42. GUI-RC reports $80.11\!\rightarrow\!82.63$ under its own prompting and evaluation protocol. The $+2.5$ shown in our table is this reported within-method gain; it is not applied to our reproduced baseline of $62.7$. Under our unified prompt, preprocessing, decoding, and evaluation setting, Qwen2.5-VL-3B obtains $62.7$. Because the starting points and protocols differ, these gains are provided only as references and do not establish a direct ranking between methods.

In GSVPO-TTRL setting (\textbf{RQ2}), we perform label-free test-time reinforcement learning on the complete
ScreenSpot-v2 collection (1,272 samples) for one epoch, without a validation
split or access to ground-truth coordinates during optimization. 
We apply full-response sequence-level GRPO: the candidate-level advantage is applied to all tokens of each independently generated response sequence. Base and local responses are optimized separately under the full screenshot and the corresponding crop, respectively. The principal settings are
listed in Table~\ref{tab:ttrl_training_details}.

\begin{table}[t]
\centering
\small
\setlength{\tabcolsep}{4pt}

\begin{tabular}{lcc}
\toprule
\textbf{Setting} & \textbf{Qwen2.5-VL-3B} & \textbf{Qwen2.5-VL-7B} \\
\midrule
Training samples & 1,272 & 1,272 \\
Epochs & 1 & 1 \\
Optimizer & AdamW & AdamW \\
Learning rate & $5\times10^{-7}$ & $5\times10^{-7}$ \\
Adam betas & $(0.9,0.95)$ & $(0.9,0.95)$ \\
Per-GPU batch size & 4 & 2 \\
Gradient accumulation & 1 & 2 \\
Effective batch size & 16 & 16 \\
Optimizer updates & 79 & 80 \\
Warm-up updates & 8 & 8 \\
LR schedule & cosine decay & cosine decay \\
Gradient clipping & 1.0 & 1.0 \\
Precision & BF16 & BF16 \\
Gradient checkpointing & enabled & enabled \\
Attention kernel & FlashAttention-2 & FlashAttention-2 \\
KL regularization coefficient & 0 & 0 \\
GPUs & 4$\times$A800-80GB & 4$\times$A800-80GB \\
\bottomrule

\end{tabular}
\caption{Training configuration for GSVPO-TTRL on ScreenSpot-V2.}
\label{tab:ttrl_training_details}
\end{table}

For each training example, the policy samples eight full-image proposals at temperature $1.0$ and performs one local re-click for each proposal, forming a 16-candidate group. A separate greedy prediction is used only to estimate coordinate-token entropy and determine the adaptive verification window; it is not included as a trainable candidate. Using the entropy of a greedy full-image prediction to determine the crop geometry provides a stable, sample-level estimate of visual uncertainty. It separates uncertainty estimation from spatial exploration: the greedy prediction controls the crop size and aspect ratio, while stochastic proposals determine the crop centers. This shared geometry makes local verification across trajectories more comparable and avoids introducing additional variability or candidate-dependent computational advantages that could confound the self-verified reward. The reward scale is $\beta=0.2$ and the spatial kernel coefficient is $k=0.1$. We use nucleus sampling with $p=0.9$, a maximum of 32 generated tokens, the test-time image budget of 99,999,999 pixels, and random seed 42. The models are trained with four-process distributed data parallelism and DeepSpeed ZeRO-2. The warm-up length is set to 10\% of the total optimizer updates (eight updates in both runs), followed by cosine decay.

Optimization on all 1,272 ScreenSpot-V2 inputs is transductive; therefore, ScreenSpot-V2 and the closely related ScreenSpot are not used as evidence of independent unseen-data generalization. Such evidence is restricted to the other four benchmarks, which are not used for training, sample selection, or hyperparameter tuning.

For \textbf{RQ3}, we train Qwen2.5-VL-3B for one epoch on 1,500 training examples using groups of eight stochastic rollouts per input. The accuracy and self-verification rewards are independently normalized within the complete base-plus-zoom candidate pool and combined as
\[
A_{\mathrm{tot}}(u_i)
=
A_{\mathrm{acc}}(u_i)
+
\alpha A_{\mathrm{sv}}(u_i),
\qquad \alpha=1.
\]
In the implementation, this is realized as the equivalent equal-weight mixture
\[
0.5A_{\mathrm{acc}}(u_i)+0.5A_{\mathrm{sv}}(u_i),
\]
which differs only by a global scale factor. We use a learning rate of $5\times10^{-7}$ with AdamW ($\beta_1=0.9$, $\beta_2=0.95$), cosine learning-rate decay, and approximately $10\%$ warm-up steps. The policy-gradient loss is scaled by $\beta=0.2$, with no KL regularization ($\beta_{\mathrm{KL}}=0$). The per-device batch size is 4 with no gradient accumulation. Rollouts use temperature $1.0$, top-$p=0.9$, and at most 32 generated tokens. Self-verification uses a kernel scale $k=0.1$. All experiments use random seed 42.

In RQ3, correctness labels are used only to construct the 1,500-example mixed diagnostic subset. The subsequent SV reward and optimization use no labels. We therefore describe this setting as label-free reward optimization on a label-selected subset.

No labeled development or evaluation examples are used to select crop ranges. Two coarse presets are fixed before evaluation using only benchmark descriptions: $[0.04,0.25]$ for tiny, densely packed targets and $[0.4,0.7]$ for larger targets requiring more context. Each preset is shared by all models on the corresponding benchmark. Fig.\ref{fig3}(c--d) provides sensitivity analysis rather than per-benchmark tuning.

\paragraph{Training-dynamics analysis.}
To analyze the evolution of binary-reward groups in Fig.~\ref{fig1}, we additionally train Qwen2.5-VL-3B for one epoch on the pre-filtered 1,500-example mixed set. This matched binary-GRPO run uses eight stochastic full-image rollouts per example, per-GPU batch size 4, learning rate $5\times10^{-7}$, AdamW with betas $(0.9,0.95)$, cosine decay with a 10\% warm-up, and seed 42. Unlike the GSVPO-TTRL run, it uses only the ground-truth binary hit/miss reward and no greedy anchor or local zoom trajectory; group composition and policy-gradient statistics are logged online throughout training. 

For the approximately 18,000 samples used as data sources, we directly selected data from UI-BERT, SeeClick, and OS-Atlas, since this part of the experiment serves as an analytical experiment and we consider it sufficient to support validation of the sample dynamics during training.

\begin{tcolorbox}[
  enhanced,
  breakable,
  colback=white,
  colframe=black,
  boxrule=0.5pt,
  arc=0pt,
  left=5pt,
  right=5pt,
  top=5pt,
  bottom=5pt,
  before skip=8pt,
  after skip=8pt
]

\refstepcounter{algorithm}
\textbf{Algorithm~\thealgorithm: Group-Relative Self-Verified Policy Optimization}
\label{alg:gsvpo}

\vspace{2pt}
\hrule
\vspace{4pt}

\begin{algorithmic}[1]
\Require Screenshot-instruction pair $x=(I,q)$; policy $\pi_\theta$;
number of stochastic proposals $K$; temperature $T$; kernel coefficient
$\kappa$; scale $\beta$
\Ensure A final candidate or a policy-update loss

\State 
Obtain a greedy response, decode its prediction, and compute its
coordinate-token distributions.

\State Compute the axis-wise entropies $(H_x,H_y)$ and determine the
verification window $(w,h)$.

\State 
Sample $K$ full-screenshot response sequences:
\Statex \hspace{\algorithmicindent}

$\displaystyle
y_i^{\mathrm{base}}
\sim
\pi_{\theta,T}(\cdot\mid I,q),
\qquad
a_i=\operatorname{Decode}(y_i^{\mathrm{base}}),
\quad i=1,\ldots,K.$

\State 
Store each base response with its native observation:
$\left(y_{a_i},o_{a_i}\right)
=
\left(y_i^{\mathrm{base}},(I,q)\right)$.

\State Construct the base candidate set $\mathcal{A}$.
For training-free inference, the greedy prediction may also be included
 together with its response and native full-screenshot
observation.

\ForAll{$a_i\in\mathcal{A}$}
    \State 
    Construct the local observation
    $I_i^{\mathrm{loc}}=C(I;a_i,w,h)$.

    \State 
    Generate a separate local response and decode its crop-relative
    coordinate:
    \Statex \hspace{\algorithmicindent}
    
    $\displaystyle
    y_i^{\mathrm{loc}}
    \sim
    \pi_{\theta,T}(\cdot\mid I_i^{\mathrm{loc}},q),
    \qquad
    \tilde v_i=\operatorname{Decode}(y_i^{\mathrm{loc}}).$

    \State 
    Map it to the original-image coordinate system and store its native
    response--observation pair:
    \Statex \hspace{\algorithmicindent}
   
    $\displaystyle
    v_i=M_i^{-1}(\tilde v_i),
    \qquad
    \left(y_{v_i},o_{v_i}\right)
    =
    \left(y_i^{\mathrm{loc}},(I_i^{\mathrm{loc}},q)\right).$
\EndFor

\State Form the verification set
$\mathcal{V}=\{v_i\}$ and the complete candidate pool
$\mathcal{U}=\mathcal{A}\cup\mathcal{V}$.

\State Set the spatial bandwidth:
\Statex \hspace{\algorithmicindent}
$\sigma=\kappa\max(w,h)$.

\ForAll{$u\in\mathcal{U}$}
    \State Compute the cross-trajectory verification density:
    \Statex \hspace{\algorithmicindent}
    $\displaystyle
    R_{\mathrm{sv}}(u)
    =
    \frac{1}{|\mathcal{V}|}
    \sum_{v_j\in\mathcal{V}}
    \exp\!\left(
    -\frac{\lVert u-v_j\rVert_2^2}{2\sigma^2}
    \right)$.
\EndFor

\State Normalize the reward over the complete candidate pool:
\Statex \hspace{\algorithmicindent}
$\displaystyle
A_{\mathrm{sv}}(u)
=
\frac{R_{\mathrm{sv}}(u)-\mu_{\mathcal{U}}}
{\sigma_{\mathcal{U}}+\epsilon}$.

\State 
For every $u\in\mathcal{U}$, evaluate its likelihood using the stored
native pair $(y_u,o_u)$:
\Statex \hspace{\algorithmicindent}

$\displaystyle
\log\pi_\theta(y_u\mid o_u)
=
\sum_t
\log\pi_\theta(y_{u,t}\mid o_u,y_{u,<t}).$

\State 
When a GRPO probability ratio is required, evaluate the current and old
policies on the same stored response and native observation:
\Statex \hspace{\algorithmicindent}

$\displaystyle
r_{u,t}
=
\frac{
\pi_\theta(y_{u,t}\mid o_u,y_{u,<t})
}{
\pi_{\theta_{\mathrm{old}}}(y_{u,t}\mid o_u,y_{u,<t})
}.$

\If{training-free inference}
    \State 
    Compute
    $\displaystyle
    z'(u)
    =
    \log\pi_\theta(y_u\mid o_u)
    +
    \beta A_{\mathrm{sv}}(u)$
    for every $u\in\mathcal{U}$.

    \State Return
    $\displaystyle
    u^\star=\arg\max_{u\in\mathcal{U}}z'(u)$.

\ElsIf{label-free test-time reinforcement learning}
    \State Detach $A_{\mathrm{sv}}$ from back-propagation.

    \State 
    Optimize
    $\displaystyle
    \mathcal{L}_{\mathrm{sv}}
    =
    -\frac{\beta}{|\mathcal{U}|}
    \sum_{u\in\mathcal{U}}
    A_{\mathrm{sv}}(u)
    \log\pi_\theta(y_u\mid o_u)$.
\EndIf

\end{algorithmic}

\vspace{4pt}
\hrule

\end{tcolorbox}

\paragraph{Stability of reward combination.}
We repeat the matched binary-only and binary-plus-SV experiments using
seeds 40, 42, and 44. The corresponding gains from adding the SV reward
are $+1.0$, $+0.8$, and $+1.5$ percentage points, respectively, with a
mean gain of $+1.1$ points.

\begin{center}
\begin{tabular}{lcccc}
\toprule
 & Seed 40 & Seed 42 & Seed 44 & Mean \\
\midrule
Binary+SV Gain (\%)& $+1.0$ & $+0.8$ & $+1.5$ & $+1.1$ \\
\bottomrule
\end{tabular}
\end{center}

The mixed subset ensures that binary GRPO initially receives informative
gradients. This experiment therefore tests whether SV provides additional
signal beyond binary supervision, rather than only resolving
all-zero-reward groups. The consistently positive but modest gains support
complementarity within this controlled setting.

\subsection{Limiting Behavior of the Spatial Bandwidth}
\label{app:bandwidth}

The kernel coefficient $\kappa$ controls the spatial tolerance of the
self-verification reward through
\[
\sigma=\kappa\max(w,h).
\]
Thus, $\kappa$ determines how strictly candidate locations must agree with the
verified predictions. Its limiting behavior clarifies the trade-off between
spatial precision and reward smoothness.

When $\kappa\rightarrow 0$, the Gaussian kernel becomes sharply concentrated:
\[
k_\sigma(u,v)
=
\exp\left(-\frac{\lVert u-v\rVert_2^2}{2\sigma^2}\right)
\longrightarrow
\begin{cases}
1, & u=v,\\
0, & u\neq v.
\end{cases}
\]
The resulting reward approaches a hard neighborhood-counting rule. This
provides strong local discrimination, but candidates that are only slightly
separated may receive nearly identical zero rewards, making the signal
sensitive to coordinate noise and reducing its ability to rank near misses.

At the opposite extreme, when $\kappa\rightarrow\infty$,
\[
k_\sigma(u,v)
\approx
1-\frac{\lVert u-v\rVert_2^2}{2\sigma^2},
\]
and all candidates receive nearly identical rewards. Consequently,
$\operatorname{std}_{u\in\mathcal{U}}[R_{\mathrm{sv}}(u)]$ approaches zero and
the group-relative advantage loses discriminative power after normalization.
Therefore, an excessively large bandwidth effectively removes the spatial
preference learned from cross-trajectory agreement.

GSVPO operates in the intermediate regime, where the bandwidth is large
enough to preserve a smooth ordering among nearby candidates but small enough
to distinguish separate spatial modes. Scaling $\sigma$ by the verification
window size makes this tolerance relative to the visual resolution of the
local observation. In all experiments, we use $\kappa=0.1$ unless otherwise
specified.

\subsection{Group Normalization of the Self-Verification Reward}
\label{app:group_normalization}

The raw spatial density $R_{\mathrm{sv}}(u)$ depends on the number and spatial
spread of verification points and is therefore not directly comparable across
different rollout groups. We convert it into a group-relative advantage by
normalizing over the complete candidate pool
$\mathcal{U}=\mathcal{A}\cup\mathcal{V}$:
\[
A_{\mathrm{sv}}(u)
=
\frac{R_{\mathrm{sv}}(u)-\mu_{\mathcal{U}}}
{\sigma_{\mathcal{U}}+\epsilon},
\]
where
\[
\mu_{\mathcal{U}}
=
\frac{1}{|\mathcal{U}|}
\sum_{u\in\mathcal{U}}R_{\mathrm{sv}}(u),
\qquad
\sigma_{\mathcal{U}}^2
=
\frac{1}{|\mathcal{U}|}
\sum_{u\in\mathcal{U}}
\bigl(R_{\mathrm{sv}}(u)-\mu_{\mathcal{U}}\bigr)^2.
\]
The centering operation removes group-specific reward offsets, while positive
rescaling does not change the ordering of candidates. Standardization also
makes the magnitude of the self-verification signal comparable across inputs
with different numbers of valid re-clicks, crop sizes, and spatial dispersions.
The small constant $\epsilon=10^{-6}$ prevents numerical instability when the
group has nearly identical rewards.

Importantly, normalization is performed over the complete base-plus-zoom pool
rather than separately over the two candidate types. Consequently, the
advantage directly compares full-screenshot proposals with their locally
verified counterparts. A candidate receives a positive advantage when its
verification density is above the group mean and a negative advantage when it
falls below the group mean. This preserves the group-relative interpretation
required by the training-free logit update and by the policy-gradient
objective.

\subsection{Score-controlled selection ablation}

To separate candidate quality from selection quality, we reuse exactly the same full-image and locally re-observed candidate pool and change only the selection score.

\begin{center}
\begin{tabular}{lc}
\toprule
Selection score & SS-Pro Acc. (\%) \\
\midrule
Native sequence score $z(u)$ & 27.6 \\
$z(u)+\beta A_{\mathrm{sv}}(u)$ & 33.2 \\
\bottomrule
\end{tabular}
\end{center}

The candidates, local re-observations, and inference cost are identical. Thus, cross-trajectory verification alone contributes $+5.6$ percentage points.

\subsection{Clarification of Eqs.~(8)--(11).}

A base response and its local refinement form a verification pair for reward construction, but they are optimized as two separately conditioned response sequences. Specifically,
\[
y_i^{\mathrm{base}}\sim\pi_\theta(\cdot\mid I,q),
\qquad
a_i=\operatorname{Decode}(y_i^{\mathrm{base}}),
\]
and
\[
I_i^{\mathrm{loc}}=C(I;a_i,w,h),
\qquad
y_i^{\mathrm{loc}}\sim\pi_\theta(\cdot\mid I_i^{\mathrm{loc}},q),
\qquad
v_i=M_i^{-1}\!\left(\operatorname{Decode}(y_i^{\mathrm{loc}})\right).
\]

Thus, the local response is generated, sequence-scored, and optimized under its crop; mapping to the original coordinate system is used only for reward computation and final selection.

In Eqs.~(8)--(11), $x_u$ denotes the native observation of candidate $u$, and $y_u$ denotes its corresponding generated response:
\[
(x_{a_i},y_{a_i})=(I,y_i^{\mathrm{base}}),
\qquad
(x_{v_i},y_{v_i})=(I_i^{\mathrm{loc}},y_i^{\mathrm{loc}}).
\]
Accordingly, the sequence likelihood is
\[
\log\pi_\theta(y_u\mid x_u,q)
=
\sum_t
\log\pi_\theta(y_{u,t}\mid x_u,q,y_{u,<t}),
\]
and the probability ratio in Eq.~(11) is
\[
r_{u,t}(\theta)
=
\frac{
\pi_\theta(y_{u,t}\mid x_u,q,y_{u,<t})
}{
\pi_{\theta_{\mathrm{old}}}(y_{u,t}\mid x_u,q,y_{u,<t})
}.
\]

The notation $\pi_\theta(u\mid x)$ in Eqs.~(8)--(11) is compact shorthand for $\pi_\theta(y_u\mid o_u)$, namely, the likelihood of the response generating candidate $u$ under its native observation.

\subsection{Inference Latency and Computational Cost}

We measure inference cost on ScreenSpot-Pro examples. Each example is processed with batch size 1 on
one NVIDIA RTX 4090; multiple GPUs only parallelize independent
examples. Latency includes image preprocessing, all model generations,
response decoding and scoring, and final candidate selection. Model
loading, warm-up, and disk I/O are excluded.

\begin{center}
\resizebox{\linewidth}{!}{
\begin{tabular}{lccccccc}
\toprule
Setting
& Acc. (\%)
& Candidates
& Model calls
& Mean latency
& P90 latency
& Mean input tokens/example
& Mean output tokens/example \\
\midrule
Direct prediction
& 13.0
& 1
& 1
& 2.411 s
& 4.351 s
& 8.19K
& 13.0 \\

Four trajectories
& 28.4
& 8
& 9
& 19.543 s
& 32.085 s
& 73.72K
& 115.6 \\

Full GSVPO
& 29.0
& 18
& 18
& 38.564 s
& 62.827 s
& 147.44K
& 231.2 \\
\bottomrule
\end{tabular}
}
\end{center}

Token counts denote the mean per-example totals accumulated across all
model calls, rather than the totals over the complete experiment. The four-trajectory setting uses four full-image proposals,
four local predictions, and one additional entropy-estimation call.
P90 denotes the 90th-percentile per-example latency, i.e., 90\% of the
examples finish within the reported time.

Full GSVPO requires approximately $16.0\times$ the mean latency of
direct prediction. However, computing the cross-trajectory reward and
selecting the final candidate require only $0.135$ ms per example on
average; nearly all additional latency comes from VLM generation. The
mean peak allocated GPU memory of full GSVPO is 8.45 GiB. The
four-trajectory configuration therefore provides a lower-cost operating
point. Table\ref{tab3} variants that reuse the same 18 candidates have identical
neural inference cost and differ only in negligible scoring and
selection overhead.

\subsection{Relationship to Alternative Reward and Sampling Strategies}

\paragraph{Comparison with DAPO.}
DAPO's dynamic sampling \citep{yu2026dapo} and GSVPO address binary-reward saturation at
different levels. DAPO retains the external binary reward and dynamically
filters groups whose outcomes are all correct or all incorrect, resampling
until the batch contains sufficiently informative groups. Consequently,
the rejected rollouts provide no policy gradient although their generation
cost has already been incurred. GSVPO instead retains such groups and
constructs a continuous advantage from cross-trajectory spatial agreement.
It can therefore distinguish candidates even when all binary outcomes in
the group are identical. DAPO is an online batch-sampling strategy, whereas
GSVPO is a label-free reward-construction mechanism; the two are
orthogonal and could be combined.

\paragraph{Comparison with Learning from Reliable Negatives.}
Learning from Reliable Negatives \citep{liu2026learning} is concurrent work first posted on
September 14, 2026. Its
Confidence-Anchored Learning filters pseudo-labels using coordinate-token
confidence and assigns distance-based binary rewards, while its
Confidence-Anchored Negative Learning variant optimizes only reliable
negative samples. GSVPO instead uses coordinate-token entropy only to
allocate the local observation window; its reward is obtained from
cross-trajectory agreement among locally re-observed predictions. It
requires neither a confidence threshold nor a confidence-anchored
pseudo-label, and assigns relative advantages to both base and local
candidates. We include this concurrent work for completeness, while not
claiming a controlled empirical ranking because the methods were evaluated
under different training and evaluation settings.

\paragraph{Comparison with ground-truth-based dense rewards.}
Distance-based and Gaussian dense rewards use the annotated target
coordinate or target region to measure each prediction's distance from
ground truth. Their dense supervision therefore remains label-dependent.
GSVPO does not evaluate distance to an annotated target. Instead, it maps
local predictions to a common screenshot coordinate system and estimates
each candidate's agreement with the resulting cross-trajectory
verification set. Thus, the distinction is not whether the reward is
continuous, but where its supervision originates: annotated target
geometry for prior dense rewards versus label-free local
self-verification for GSVPO.

\begin{center}
\resizebox{\linewidth}{!}{
\begin{tabular}{lccc}
\toprule
Method family
& External target labels
& Treatment of binary-degenerate groups
& Primary mechanism \\
\midrule
Ground-truth dense rewards
& Required
& Dense target-distance signal
& Distance to annotated target \\
DAPO dynamic sampling
& Required
& Discard and resample
& Online group filtering \\
Reliable Negatives
& Not required
& Learn from confidence-filtered negatives
& Confidence-anchored pseudo-labeling \\
GSVPO
& Not required
& Retain and assign relative advantages
& Cross-trajectory local verification \\
\bottomrule
\end{tabular}
}
\end{center}

\paragraph{Why coordinate-token entropy regulates the crop.}
Coordinate-token entropy is used as a model-intrinsic measure of
localization uncertainty, not as a direct estimator of physical target
size. This interpretation is consistent with recent evidence. Li
et al.~\citep{li2026role} observe that high-entropy tokens in
visual grounding are concentrated in predicted coordinate values.
Luo et al.~\citep{luo2025task} report a correlation between model
uncertainty and preferred visual resolution. Gr\"opl
et al.~\citep{gropl2026entropy} further use next-token entropy
gradients to retrieve visual evidence and guide iterative zooming.

Our specific entropy-to-crop mapping is supported by the controlled
ablations in Fig.\ref{fig3}(c--d). On ScreenSpot-Pro, a $0.3\times0.3$ crop
outperforms a $0.5\times0.5$ crop by 1.9 points, whereas a
$0.7\times0.7$ crop decreases accuracy by 4.8 points. At a fixed crop
area, extending the crop along the higher-entropy coordinate axis
improves accuracy by 3.2 points, while compressing that axis decreases
accuracy by 1.4 points. Entropy therefore controls the
magnification--context trade-off within a fixed benchmark-level range;
we do not assume a monotonic correspondence between entropy and target
size.

\subsection{Compute-Matched Best-of-$N$ Comparison}

We compare GSVPO with direct best-of-$N$ sampling on the same fixed ScreenSpot-Pro examples. All methods use the same model and sampling
configuration, and $N$ denotes the total number of VLM generations.
Direct native-score BoN draws all $N$ candidates from the full screenshot
and selects the candidate with the highest native sequence score. GSVPO
allocates the same generation budget to paired full-image proposals and
local re-observations. We additionally report Direct oracle, which counts
an example as correct if any direct candidate hits the target. It uses
ground-truth boxes and is therefore a non-deployable upper bound on
direct-sampling candidate coverage.

\begin{center}
\begin{tabular}{lccccc}
\toprule
Method
& $N=1$
& $N=2$
& $N=4$
& $N=8$
& $N=18$ \\
\midrule
Direct native-score BoN
& 13.0
& 13.4
& 13.8
& 13.8
& 15.0 \\

Direct oracle
& 13.0
& 14.2
& 17.4
& 22.0
& 27.0 \\

GSVPO
& --
& 23.6
& 26.8& 29.0& 33.2\\
\bottomrule
\end{tabular}
\end{center}

All values are grounding accuracy (\%). Under every matched generation
budget, GSVPO outperforms direct native-score sampling. At $N=18$,
GSVPO achieves 33.2\%, compared with 15.0\% for deployable direct BoN
and 27.0\% for its non-deployable oracle coverage. These results show
that the improvement is not explained by additional sampling alone:
local re-observation improves candidate coverage, while the
score-controlled ablation reported above separately verifies the
contribution of cross-trajectory selection.

\end{document}